\documentclass{article}
\usepackage{iclr2027_conference,times}

\usepackage{amsmath,amsfonts,bm}

\def\eqref#1{equation~\ref{#1}}

\def\1{\bm{1}}

\DeclareMathAlphabet{\mathsfit}{\encodingdefault}{\sfdefault}{m}{sl}
\SetMathAlphabet{\mathsfit}{bold}{\encodingdefault}{\sfdefault}{bx}{n}

\usepackage[section]{placeins}
\usepackage{hyperref}
\hypersetup{pdfborder={0 0 0}}
\usepackage{url}
\usepackage{booktabs}
\usepackage{amsmath,amssymb,amsthm}
\usepackage{graphicx}
\usepackage{xcolor}
\usepackage{enumitem}
\usepackage{makecell}
\usepackage{algorithm}
\usepackage{algpseudocode}

\newcommand{\rev}[1]{#1}
\newenvironment{revblock}{}{}
\theoremstyle{definition}
\newtheorem{lemma}{Lemma}
\newcommand{\tax}{\mathrm{TAX}}
\newcommand{\sd}{\mathrm{sd}}

\iclrfinalcopy 
\title{Confidence Inflation from RL Post-Training in Video Language Models}

\author{Yunsoo Kim, Jiacheng Qiu, Charles B. Mikell, Petar M. Djuri\'c, Sima Mofakham \\
Stony Brook University \\
\texttt{yunsoo.kim@stonybrook.edu}}

\makeatletter
\def\@maketitle{\vbox{\hsize\textwidth\centering
{\LARGE\sc \@title\par}
\lhead{Preprint}
\begin{tabular}[t]{c}\bf\rule{\z@}{24pt}\@author\end{tabular}\par
\vskip 0.3in minus 0.1in}}
\makeatother
\begin{document}
\maketitle

\begin{abstract}
Reinforcement learning with verifiable rewards (RLVR) can improve answer accuracy in video multimodal LLMs, but its effect on their confidence has not been measured. We compare two checkpoints item by item through the option-letter distribution, which serves as the confidence readout, and restrict the primary analysis to items that both checkpoints answer incorrectly, so that changes in confidence are separated from changes in correctness. On that set, RL post-training systematically raises confidence, usually without a change in the predicted answer. We call this effect confidence inflation and its paired estimate the calibration tax. The tax replicates across three benchmarks and three model scales, and its distribution over question types is associated with the post-training recipe rather than with the measures of item difficulty we considered. Much of it comes from an item-dependent rescaling of the option logits that preserves the predicted option but changes the confidence assigned to it. On HERBench, among items whose prediction did not change, a fixed confidence threshold of $0.8$ accepts $59\%$ more items after RL, and the error rate among them rises from $27.6\%$ to $36.2\%$. Reward-side interventions move the readout, but their effects do not replicate across training runs. A label-free global rescaling after training removes $68\%$ of the tax with no change in accuracy. Our method, \textbf{Reference Margin Anchoring (RMA)}, instead adds a two-sided penalty during RL that anchors the readout margin to that of the frozen reference model already used by the KL term. Across four independent $1200$-step runs, RMA removes $58\%$ to $95\%$ of the tax (mean $73\%$) and largely restores the SFT operating point at fixed thresholds, at an average accuracy cost of $0.8$ points, about the size of the accuracy gain of RL over SFT at this training length. The reduction transfers to the option letters the model emits.
\end{abstract}

\section{Introduction}
Reinforcement learning with verifiable rewards (RLVR) \citep{lambert2024tulu3} is now the standard final stage for video multimodal
LLMs. It optimizes a binary correctness signal, $R_{\text{correctness}}(y, y^*) = \mathbf{1}[y \equiv y^*]$,
where $\equiv$ denotes the verifier's judgment that the model's output $y$ counts
as the ground-truth answer $y^*$ \citep{rlcr}. In our multiple-choice setting, that means agreement on the selected option. The signal pays the same whether a model is
confidently right or merely lucky, and penalizes a confident error exactly the same as it penalizes an honest one. 

\begin{figure}[t]
\centering
\includegraphics[width=\linewidth]{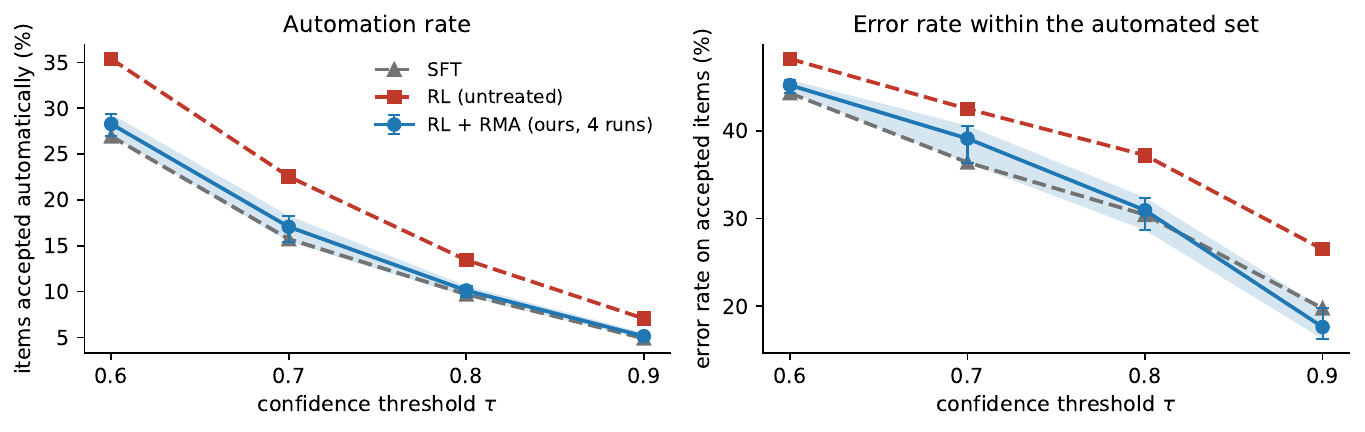}
\caption{The cost of video RL post-training and its removal on HERBench (Qwen2.5-VL-7B trained by us with the Video-R1 recipe for $1200$ steps, $224$ px), \rev{on the $1659$ items where the SFT, untreated RL and all four RMA checkpoints emit the same prediction, so accuracy is identical ($0.367$) and every difference is confidence alone.} Post-training pushes more items past any fixed threshold (left) and makes a larger fraction of those wrong (right). \rev{RMA (\S\ref{sec:rma}, mean and range of four runs) removes most of both increases.}}
\label{fig:oppoint}
\end{figure}

In the text domain, RLVR-trained reasoning models are known to become overconfident \citep{bereket2025}, and calibration-aware objectives have been proposed in response \citep{rlcr,capo,dcpo}. This matters when a system sends its uncertain cases to a human through a fixed confidence threshold, since after post-training the same threshold lets more wrong answers pass \rev{(Figure~\ref{fig:oppoint})}.

Whether the same happens in video, where the reward is usually \emph{shaped} and pays extra for temporal order or grounded
spatial evidence, has not been measured. One
reason is methodological, since an absolute calibration metric confounds what
post-training did with what the checkpoint already carried.

This work began with three questions. \textbf{(1)} Does video RLVR inflate confidence on the answers it gets wrong, and if so, where does the inflation concentrate? \textbf{(2)} Is the inflation a change in which option the model prefers, or only in how strongly it prefers it? \textbf{(3)} Can this confidence inflation be removed without giving back the accuracy gained from the reward?

We address the first question with an item-matched estimator that measures the change in confidence on examples that both checkpoints answer incorrectly. We call the phenomenon confidence inflation and the quantity this estimator measures the calibration tax. We address the second by decomposing the change in the option-logit readout into a scalar rescaling and a residual component. This decomposition identifies the readout margin as a natural target for controlling confidence inflation. We address the third with two corrections built on this structure in Section~\ref{sec:method}, and Section~\ref{sec:exp} shows that they remove most of the tax \rev{with little change in accuracy}.

 Our contributions are as follows.

\begin{itemize}[leftmargin=1.5em,itemsep=2pt,topsep=3pt]
\item \textbf{A paired characterization of RL-induced confidence inflation}: We introduce an item-matched analysis that isolates the change in confidence induced by RL post-training on examples that both checkpoints answer incorrectly. We find that RL systematically increases confidence on these shared failures, usually without changing the predicted answer ($88\%$ of them). Much of this increase is explained by an item-specific rescaling of the option-logit readout, with one scaling factor per item reproducing $72\%$ of the measured increase at $300$ steps. (\S\ref{sec:diagnosis})
\item \textbf{Two methods for correcting RL-induced confidence inflation}: Both follow from the rescaling structure. Our method Reference Margin Anchoring (RMA) constrains the readout margin relative to the reference model during RL training and \rev{removes an average of $73\%$ of the tax measured at the letter readout across four $1200$-step runs, and at least $58\%$ in every run, at an average accuracy cost of $0.8$ points.} When retraining is not possible, a label-free post-training correction folds a mean rescaling into the output embedding and removes $68\%$ of the tax with predictions unchanged in exact arithmetic. (\S\ref{sec:method})
\item \textbf{A systematic study of where confidence inflation can be controlled}: We evaluate interventions in the reward and on the post-hoc logits. They produce limited or inconsistent reductions, which identifies the readout margin as the most effective point of intervention among those we tested. Reward-side penalties also produce substantial run-to-run variability, so we explicitly account for replication variability in their evaluation, and fixing the rollout sampling seed removes most of the variability between untreated runs. (\S\ref{sec:exp})
\end{itemize}

\section{Diagnosis}\label{sec:diagnosis}
\subsection{Setup and paired estimator}\label{sec:setup}

\textbf{Models.} Four checkpoints share one initialization, Qwen2.5-VL-7B-Instruct
\citep{qwen25vl} (INIT). Video-R1 \citep{videor1} applies CoT-SFT (SFT), then T-GRPO RL (RL), and we use the released checkpoints of both stages.
Open-o3-Video \citep{openo3} (OPEN-O3) starts from the same initialization but applies an independent
two-stage SFT then GSPO \citep{gspo} with grounding supervision over timestamps and bounding boxes. 

\textbf{Benchmarks.} We use three multiple-choice video-QA benchmarks. HERBench \citep{herbench} with twelve question types, five options, and $2000$ items (INIT accuracy ${\approx}0.36$), and NExT-QA \citep{nextqa} with eight question types, five options, and the first $800$ validation items that have an available video (INIT accuracy ${\approx}0.81$) differ sharply in difficulty, and TVBench \citep{tvbench} serves for replication.

\textbf{Confidence measurement.} These checkpoints normally emit a CoT before the answer, but after a CoT the answer-letter confidence averages $0.98$ or more on $400$ random HERBench items for every checkpoint we tested, which leaves no room to measure a change, so we skip the CoT. We run the model once on each item and read the logits at the position where the answer would begin. We restrict them to the $k$ space-prefixed option-letter tokens, apply a softmax over that set, and take the maximum probability as the confidence, which can never fall below $1/k$. This is a fixed probe, since the model emits the letter without a leading space. \rev{For the public pair at 224 px, reading the emitted letters instead gives a tax of $+2.52$ ($t{=}10.9$) against $+4.36$ ($t{=}20.2$) under the main readout, and the two readouts pick the same option on 83 to $85\%$ of items (\S\ref{app:readout}). These values are at $224$ px, whereas the $+3.74$ of \S\ref{sec:core} is at $448$ px, and the tax is positive at both resolutions. For our trained checkpoints, \S\ref{app:emitted} repeats every main result on the emitted letters.}

\textbf{Paired estimator.} For checkpoints $A$ and $B$, the core set is the items that both answer incorrectly, and
\begin{equation}
\tax(A{\to}B) = \mathbb{E}_{\text{core}}\left[\text{conf}_B - \text{conf}_A\right],
\label{eq:tax}
\end{equation}
reported in percentage points (pp). \rev{Because the same items are compared across checkpoints, the paired difference controls for fixed item-level difficulty.} Statistics are paired $t$-tests over items. Unless noted, the diagnosis in \S\ref{sec:core} to \S\ref{sec:broad} evaluates at $16$ frames and
$448$ px, and everything from \S\ref{sec:structure} onward, including the training study, at $16$ frames
and $224$ px.

The calibration tax measures a conditional change in confidence relative to a reference checkpoint. A positive value alone does not establish poorer probabilistic calibration. On questions with unchanged correctness, the change in the discrimination slope, defined as the mean confidence on correct answers minus the mean confidence on incorrect answers, equals the mean confidence change on correct answers minus the calibration tax.

\subsection{RL raises confidence on the items it gets wrong}\label{sec:core}
\textbf{Post-training raises confidence on the answers the model gets wrong.} On the full $2000$-item HERBench set, $\tax(\text{SFT}{\to}\text{RL}) = +3.74$ ($t{=}17.83$) over
the $1220$ items both checkpoints answer incorrectly, against a mean SFT confidence of $45.3\%$ on the same
items. The effect is not tied to one benchmark or one frame budget, since it is positive and significant in
all four benchmark $\times$ frame-budget cells we measured (Table~\ref{tab:cells}). Accuracy does not fall (Table~\ref{tab:aggregates}), so the tax is not a by-product of
degraded answers.  

\subsection{Same answer, more confidence, and a displaced operating point}\label{sec:threshold}
\textbf{RL leaves the wrong answers intact and raises the confidence attached to them.} Restricting to HERBench items where both checkpoints emit the identical wrong letter, the tax does not shrink.
On $1075$ of the $1220$ shared failures ($88\%$) the two checkpoints pick the same wrong option, and on
that subset the tax is $+4.08$ ($t{=}17.88$) against $+3.74$ on all of them.  

Post-training raises confidence without changing which option wins, \rev{yet every rank-based diagnostic we measured stays essentially flat, leaving the tax hidden from the checks practitioners usually run}. The AUROC for separating correct from incorrect answers moves only from $0.674$ to $0.665$, and the area
under the risk-coverage curve is essentially unchanged ($0.495$ against $0.492$,
Table~\ref{tab:aggregates}). A deployment, however, selects a threshold rather than a coverage. On the $1720$ items where the
public SFT and RL checkpoints emit the identical prediction, accuracy is the same for both ($0.375$), yet
auto-processing everything with confidence of at least $0.8$ sends $59\%$ more items to automatic handling
and raises the error rate among them from $27.6\%$ to $36.2\%$ (Table~\ref{tab:threshold_public}).

\subsection{Where the tax concentrates, and its replication}\label{sec:broad}
\textbf{\rev{The distribution of the tax across question types is associated with the post-training recipe and is not explained by item difficulty.}} The tax is positive on $11$ of $12$ HERBench types and significant on $9$. Across types, SFT accuracy explains almost none of it ($R^2{=}0.02$), and in an item-level regression question type absorbs what difficulty would explain, but not the reverse (\S\ref{app:broad}). The pattern instead differs between the two post-training recipes. T-GRPO, whose reward adds a bonus for temporal order, concentrates the tax at $2.5$ times its own mean on action counting, while Open-o3, whose reward adds grounded spatial evidence, concentrates it at $2.3$ times its mean on false-object memory, and the two profiles cross on most types (Figure~\ref{fig:recipe}). The two recipes also differ in optimizer, SFT data and auxiliary supervision, so this is an association with the recipe rather than a controlled attribution to the reward (\S\ref{sec:recipe}). The contrast survives removing a meta-option confound. Two HERBench types offer an option stating that the listed descriptions do not match the video, and RL grows more confident in it even though none of the $31{,}470$ multiple-choice training items offers such an option (\S\ref{sec:metaoption}). Without the items that contain it, the tax is still $+2.79$.

It is not a property of this checkpoint pair or benchmark. On the full $1963$-item TVBench the same public pair gives $+1.57$ ($t{=}12.02$, $1097$ shared failures) at slightly higher accuracy after RL ($0.404$ to $0.412$), and on the InternVL3.5 family the tax appears at 2B, 8B and 14B, growing
rather than attenuating with scale, while the ranking of affected types is model-specific. Both stacks share a Qwen-family backbone, so backbone independence is not established.

\subsection{Much of the tax is a per-item rescaling of the readout}\label{sec:structure}

\begin{figure}[t]
\centering
\includegraphics[width=\linewidth]{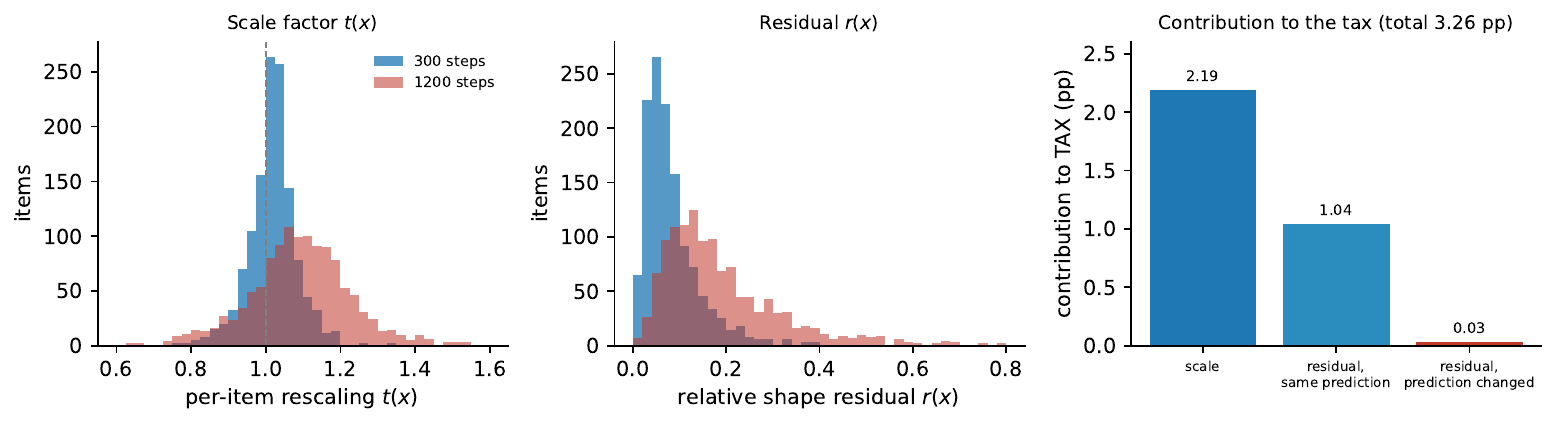}
\caption{What the tax is. \textbf{Left}: the per-item rescaling $t(x)$ of Eq.~\ref{eq:decomp} ($1.019 \pm 0.068$ at $300$ steps, $1.093 \pm 0.162$ at $1200$). \textbf{Center}: the relative residual $r(x)$ (median $0.067$ and $0.156$), so RL rescales the readout far more than it reorients it. \textbf{Right}: the $1200$-step tax on shared failures, two thirds of it from the scale and $99\%$ of it on items whose predicted option does not change.}
\label{fig:decomp}
\end{figure}

From here on we analyze checkpoints we trained ourselves from the public SFT checkpoint with the Video-R1 recipe (\S\ref{app:training}), evaluated on HERBench at $224$ px, so that every intervention shares one reference. Their tax values ($+0.64$ at $300$ steps and $+3.26$ at $1200$) are therefore not comparable in size to the $+3.74$ of \S\ref{sec:core}.

The estimator reports a scalar per item, but the readout is a vector. Writing $z^{\text{SFT}}$ and
$z^{\text{RL}}$ for the mean-centered option-letter logits of a both-wrong item, we ask how much of
the tax is a change in the \emph{magnitude} of that vector and how much in its \emph{direction}:
\begin{equation}
z^{\text{RL}} \;=\; t(x)\, z^{\text{SFT}} + e(x),
\qquad
t(x) = \frac{\langle z^{\text{RL}}, z^{\text{SFT}}\rangle}{\lVert z^{\text{SFT}}\rVert^{2}},
\qquad
r(x) = \frac{\lVert e(x) \rVert}{\lVert z^{\text{RL}}\rVert}.
\label{eq:decomp}
\end{equation}
We fit one scalar for each item by least squares, so $e(x)$ is whatever that single scalar fails to explain, and $r(x)$ measures how large it is relative to $z^{\text{RL}}$. That remainder is small. Its median is $0.067$ and it stays below $0.155$ on $90\%$ of items, and replacing $z^{\text{RL}}$ with $t(x)\,z^{\text{SFT}}$ reproduces $72\%$ of the tax at $300$ steps. RL therefore changes mainly the magnitude of the option-logit vector and leaves its direction nearly untouched on nine items in ten. The scalar itself is close to one on average but spread out across items (mean $1.019$, standard deviation $0.068$), and the same structure appears on TVBench (mean $1.020$, median residual $0.068$).

The decomposition changes with training. Both parts grow, but the scale grows faster, reaching a mean of $1.093$ at $1200$ steps against a median remainder of $0.156$, which is why the constant correction of \S\ref{sec:tbar} removes a larger share of the tax there. At $1200$ steps the scale component carries two thirds of the tax and the residual on items whose prediction stays the same carries almost all of the rest, so $99\%$ of the tax sits on items whose predicted option does not change (Figure~\ref{fig:decomp}, right). 

\rev{A positive rescaling keeps the option order within an item, but because $t(x)$ varies across items it can reorder confidence across items. The decomposition alone therefore does not guarantee stable rank metrics, so we measure them directly, and AUROC and the risk-coverage curve stay stable at every $1200$-step checkpoint (AURC $0.512$ to $0.519$, \S\ref{app:selective}). At $1200$ steps, per-item scales reproduce $67$, $80$ and $102\%$ of the shared-failure shift on the spaced readout, the emitted readout and TVBench, against $58\pm1.5$, $76\pm1.1$ and $47\pm7\%$ with the scales permuted across items (none of $200$ permutations reached the observed value, $p<0.005$).}

\subsection{The rescaling is barely recoverable from one model}\label{sec:identify}
\textbf{A deployer holding only the RL checkpoint gains almost nothing from estimating $t(x)$.} Knowing
the true $t(x)$ would cut the tax to a fifth at exactly zero accuracy cost, since a positive rescaling
cannot reorder options. Estimating it from the checkpoint itself recovers little of that
(Table~\ref{tab:ident}). A ridge regression on the last-layer hidden state reaches $R^2 = 0.13$ out of
sample and leaves $39\%$ of the tax, against $44\%$ for a single global constant.  

Much of $t(x)$ is not a property of the item at all. Fitted separately for two training runs of the same configuration, the two sets of values correlate at only $0.544$, and at $0.640$ with the rollout randomness fixed, so what the predictors miss is a property of the optimization run. 

\begin{table}[t]
\centering\small
\caption{Recovering the per-item rescaling $t(x)$ of Eq.~\ref{eq:decomp}. We split the shared failures
into two halves, fit on one half, and report results on the other ($n{=}620$). ``Tax kept'' is the
fraction of the tax that survives each correction, so lower is better. The oracle uses the true $t(x)$
and is not available in practice. The predictor is a ridge regression on the checkpoint's
$3584$-dimensional last-layer hidden state, and we chose its regularization on the reported half, so that row
is optimistic. Table~\ref{tab:posthoc} uses a different split, where the constant keeps $37.6\%$ and the oracle $26.0\%$.}
\label{tab:ident}
\begin{tabular}{lcc}
\toprule
correction & $R^2$ for $t(x)$ & tax kept\\
\midrule
none & $-$ & $100\%$\\
oracle per-item $t(x)$ & $1.00$ & $20\%$\\
per-item $t(x)$ from the hidden state & $0.13$ & $39\%$\\
global mean $\bar t$ & $-$ & $44\%$\\
\bottomrule
\end{tabular}
\end{table}

\section{Method}\label{sec:method}
\begin{figure}[t]
\centering
\includegraphics[width=.82\linewidth]{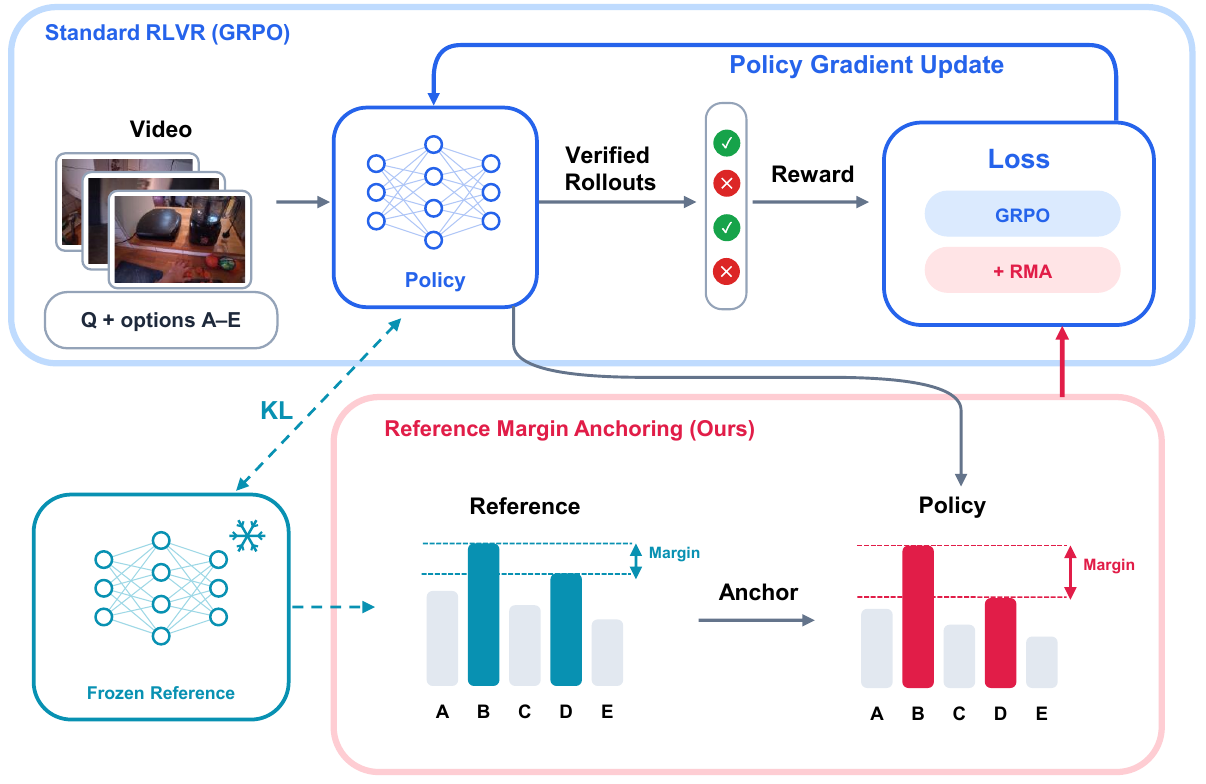}
\caption{\rev{Overview of Reference Margin Anchoring (RMA). RMA reads the option-letter logits of the policy and the frozen reference, and penalizes the policy when its top-1 margin moves away from the reference margin (Eq.~\ref{eq:rma}). The penalty is applied only on items the reference answers correctly.}}
\label{fig:schematic_rma}
\end{figure}

The main idea is to hold the model's readout confidence, during RL training, at the level its own frozen reference already provides. Our method, \textbf{Reference Margin Anchoring (RMA, \S\ref{sec:rma})}, penalizes the policy for moving the top-1 readout margin away from the reference's. \rev{Figure~\ref{fig:schematic_rma} shows where RMA enters the GRPO training loop.}

We place the penalty directly at the readout because the tax is measured there and the experiments in \S\ref{sec:reward} show that indirect reward-side interventions do not control it reliably. RMA therefore acts directly on the quantity whose change is associated with confidence inflation.

\subsection{Reference-matched rescaling}\label{sec:tbar}
The decomposition prescribes its own post-hoc correction. We take the constant to be the mean of the
per-item rescaling of Eq.~\ref{eq:decomp}, and fold its inverse into the output embedding:
\begin{equation}
\bar t = \mathbb{E}_x\!\left[t(x)\right],
\qquad
W_{\text{out}} \;\leftarrow\; W_{\text{out}} / \bar t .
\label{eq:tbar}
\end{equation}
The expectation runs over all evaluation items. The producer computes $\bar t$ offline from the checkpoint pair, with no labels and no held-out set,
and what ships is a single reference-free checkpoint. Because $\bar t > 0$, dividing every
logit by it preserves their order, so this changes no prediction of the model on any input, only the magnitudes of the confidences. \rev{For the evaluation in Table~\ref{tab:posthoc}, the scale is estimated on one half of the items and applied to the other. Because it needs no labels, at deployment it can be estimated on the unlabeled target items themselves.}

Dividing the output embedding $W_{\text{out}}$ by $\bar t$ and re-running the full evaluation takes the
tax from $+0.64$ to $+0.26$ at $300$ steps and from $+3.26$ to $+1.04$ at $1200$, with accuracy unchanged
in both cases and three of $2000$ predictions moving, all on ties in half precision. That is $59\%$ and $68\%$ of the tax removed, so the correction works better as the problem grows.  It assumes that a tax exists, so it should not be applied when $\bar t$ is already close to one, and it cannot help items whose change lies mostly in the residual $e(x)$.

\subsection{Reference margin anchoring (RMA)}\label{sec:rma}
On the both-wrong set the growth of the top-1 margin $m = z_{(1)} - z_{(2)}$, the gap between the largest and second-largest option logit, correlates with the per-item tax at $\rho{=}0.88$ at both $300$ and $1200$ steps, and capping $m$ at its SFT value in the stored logits removes the tax entirely. These observations identify the readout margin as a direct control variable for the confidence inflation measured by TAX. The design principle is to hold the policy's margin at the value the frozen reference already gives. We therefore apply the penalty only on training items that the reference answers correctly, so that the target margin comes from a reference prediction whose top-ranked option is the gold answer. Both $m_\theta$ and $m_{\text{ref}}$ come from one extra forward pass without CoT, and RMA adds
\begin{equation}
\mathcal{L}_{\text{RMA}} = \beta\,\mathbf{1}[\hat y_{\text{ref}} = y]\;
\phi\!\left(m_\theta - m_{\text{ref}}\right),
\qquad \phi \in \{\max(0,\cdot),\; |\cdot|\}.
\label{eq:rma}
\end{equation}
This term is added to the GRPO objective \citep{grpo}, $\mathcal{L} = \mathcal{L}_{\text{GRPO}} + \mathcal{L}_{\text{RMA}}$,
and nothing else in the recipe changes\rev{, apart from the auxiliary term described below}. The penalty reaches the both-wrong items on which the tax is measured because the rescaling it controls is carried by parameters shared across all items. 
The choice of $\phi$ decides whether the penalty has a destination. With $\phi = \max(0,\cdot)$ the loss
vanishes once the margin falls below the reference, so nothing restores it. Because the margin moves through parameters that all items share, the one-sided penalty also lowers items already below the reference, and the margin gap keeps falling. The tax then passes zero, reaching $-0.75$ and $-0.94$ in two runs at
$\beta{=}0.15$ and $-0.24$ at $\beta{=}0.50$. With
$\phi = |\cdot|$ there is a fixed point at $m_\theta = m_{\text{ref}}$, so $\beta$ sets how tightly the
margin is held rather than how far it drifts, which is why the result in
\S\ref{sec:exp} depends little on $\beta$.
\rev{As implemented, RMA also includes a small auxiliary cross-entropy term on items that the reference answers correctly and the policy answers wrongly (weight $0.10$, \S\ref{app:training}), and removing it leaves the reduction within the range of the four full runs (\S\ref{app:aux}).}

\section{Experiments}\label{sec:exp}
Table~\ref{tab:allmethods} places both corrections next to the untreated checkpoint and a published calibration objective ported to this setting.

\begin{table}[!ht]
\centering\small
\caption{Standard calibration measures alongside the paired tax against the SFT reference (HERBench, $224$ px, ECE with $15$ bins, multiclass Brier). RMA uses $\beta{=}0.45$. Accuracy cost is in points against the untreated run of the same length. \rev{The $1200$-step RMA row gives the range over four independent runs (\S\ref{app:replication}). Arrows mark the better direction, and a paired tax closer to $0$ is better.}}
\label{tab:allmethods}
\setlength{\tabcolsep}{3pt}
\resizebox{\linewidth}{!}{%
\begin{tabular}{lccccccc}
\toprule
& steps & \rev{TAX (pp) $\to 0$} & \rev{ECE $\downarrow$} & \rev{Brier $\downarrow$} & \rev{AUROC $\uparrow$} & \rev{acc.\ cost $\downarrow$} & retraining\\
\midrule
SFT reference & $-$ & $-$ & $0.140$ & $0.776$ & $0.660$ & $-$ & $-$\\
RL, untreated & 1200 & $+3.26$ & $0.166$ & $0.789$ & $0.650$ & $-$ & $-$\\
\rev{\textbf{RMA (4 runs)}} & 1200 & \rev{$+0.16$--$1.38$} & \rev{$0.138$--$0.159$} & \rev{$0.777$--$0.785$} & \rev{$0.648$--$0.661$} & \rev{$0.20$--$1.40$} & yes\\
\textbf{rescaling by $\bar t$} & 1200 & $+1.04$ & $0.143$ & $0.778$ & $0.651$ & \textbf{none} & \textbf{no}\\
RLCR-style Brier \citep{rlcr} & 1200 & $+3.12$ & $0.165$ & $0.790$ & $0.652$ & $0.15$ & yes\\
\midrule
RL, untreated & 300 & $+0.64$ & $0.138$ & $0.779$ & $0.646$ & $-$ & $-$\\
\textbf{RMA} & 300 & $-0.03$ & $0.138$ & $0.776$ & $0.650$ & $0.50$ & yes\\
RLCR-style Brier \citep{rlcr} & 300 & $-0.29$ & $0.134$ & $0.774$ & $0.649$ & $0.20$ & yes\\
\bottomrule
\end{tabular}}
\end{table}

\subsection{RMA removes the tax across penalty strengths and training lengths}\label{sec:rmaresults}

Every $\beta$ from $0.45$ to $0.90$ puts the tax within $\pm 0.13$ of zero and returns the mean
rescaling to $\bar t \approx 1$ (Table~\ref{tab:strength}). The two-sided penalty therefore needs essentially no tuning, unlike the
reward-side penalties of \S\ref{sec:reward}, where no choice of strength gave relief that survived
replication. These runs had no fixed rollout seed, so the claim rests on all seven two-sided runs falling below both untreated runs, which happens by chance with probability $1/36 \approx 0.03$.

\begin{table}[!ht]
\centering\small
\caption{RMA across penalty strength $\beta$ at $300$ steps, two runs per strength except the single runs at one-sided $0.50$ and two-sided $0.90$. The item-level standard error of each tax is about $0.06$. Figure~\ref{fig:strength} plots the tax column. Accuracies are shown to four decimals, the resolution of one item out of $2000$.}
\label{tab:strength}
\begin{tabular}{lccc}
\toprule
$\beta$ & TAX (pp) & accuracy & $\bar t$\\
\midrule
0 (untreated) & $+0.641$ / $+0.702$ & $0.3545$ / $0.3505$ & $1.019$ \\
\midrule
\multicolumn{4}{l}{\emph{one-sided}, $\phi=\max(0,\cdot)$} \\
$0.15$ & $-0.749$ / $-0.940$ & $0.3505$ / $0.3470$ & $0.972$ / $0.965$ \\
$0.50$ & $-0.243$ & $0.3485$ & $0.976$ \\
\midrule
\multicolumn{4}{l}{\emph{two-sided}, $\phi=|\cdot|$} \\
$0.30$ & $+0.317$ / $+0.142$ & $0.3540$ / $0.3495$ & $1.016$ / $1.004$ \\
\textbf{0.45} & $\mathbf{-0.026}$ / $\mathbf{+0.039}$ & $0.3495$ / $0.3505$ & $0.996$ / $1.003$ \\
$0.60$ & $-0.125$ / $+0.124$ & $0.3510$ / $0.3485$ & $0.998$ / $0.994$ \\
$0.90$ & $+0.088$ & $0.3475$ & $1.000$ \\
\bottomrule
\end{tabular}
\end{table}

\begin{figure}[!ht]
\centering
\includegraphics[width=.62\linewidth]{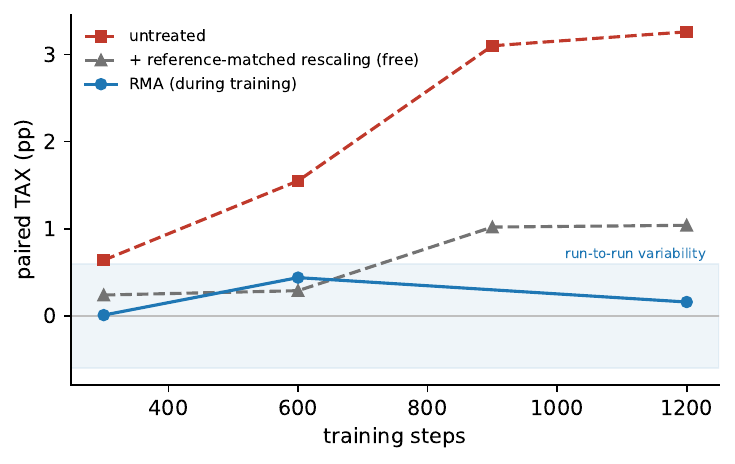}
\caption{Both corrections across training length under one SFT reference. The untreated tax rises about $4.8\times$ between $300$ and $900$ steps and then saturates. Rescaling by $\bar t$ leaves between a fifth and two fifths of it. \rev{The RMA curve is run 1 (all four runs in \S\ref{app:replication}).}}
\label{fig:traj}
\end{figure}

\textbf{The tax grows with training, saturates, and the penalty reduces it.} The $300$-step regime understates the problem, so we trained the same recipe to $1200$ steps and evaluated every saved checkpoint against the same SFT reference. The untreated tax rises $4.8\times$ and then flattens (Figure~\ref{fig:traj}). \rev{Across four independent $1200$-step runs, RMA leaves $+0.16$ to $+1.38$, removing $95$, $58$, $58$ and $79\%$ (mean $73\%$) of the tax of the first untreated run and $64$ to $96\%$ against the mean of two untreated runs (\S\ref{app:replication}), while the RLCR-style objective leaves $+3.12$. On the letters the model actually emits, the four runs remove $92$, $61$, $61$ and $88\%$ of an untreated tax of $+3.93$ (\S\ref{app:emitted}).}

\textbf{\rev{RMA makes fixed confidence thresholds more reliable.}} \rev{On the $1659$ items where all six checkpoints emit the same prediction, every RMA run lowers both the share of items accepted and the error rate among them relative to untreated RL (Table~\ref{tab:oppoint}). The same holds on all items, including those whose prediction changes, at every threshold from $0.6$ to $0.9$ on both readouts ($32$ of $32$ comparisons, \S\ref{app:selective}). Accuracy changes little. Without CoT, the four runs reach $0.341$ to $0.353$ against $0.355$ for untreated RL, and none differs significantly from SFT. The accuracy gain of RL over SFT is itself small and not significant at this length ($+0.85$ points, $95\%$ CI $-0.17$ to $+1.87$, \S\ref{app:replication}).}

\begin{table}[!ht]
\centering\small
\caption{Operating point at $1200$ steps on the \rev{$1659$ items where SFT, untreated RL and all four RMA runs predict the same option (accuracy $0.367$). RMA values are ranges over the four runs.} ``auto'' is the fraction of items with confidence at least $\tau$, and ``err'' is the error rate among them.}
\label{tab:oppoint}
\begin{tabular}{lcccccc}
\toprule
& \multicolumn{2}{c}{SFT} & \multicolumn{2}{c}{RL untreated} & \multicolumn{2}{c}{\rev{RMA (4 runs)}}\\
\cmidrule(lr){2-3}\cmidrule(lr){4-5}\cmidrule(lr){6-7}
$\tau$ & auto & err & auto & err & auto & err\\
\midrule
$0.60$ & \rev{$26.9\%$} & $0.443$ & \rev{$35.4\%$} & $0.482$ & \rev{$27.0$--$29.4\%$} & \rev{$\mathbf{0.444}$--$\mathbf{0.458}$}\\
$0.70$ & \rev{$15.7\%$} & $0.364$ & \rev{$22.5\%$} & $0.425$ & \rev{$15.4$--$18.3\%$} & \rev{$\mathbf{0.363}$--$\mathbf{0.406}$}\\
$0.80$ & \rev{$9.7\%$} & $0.304$ & \rev{$13.4\%$} & $0.372$ & \rev{$9.5$--$10.6\%$} & \rev{$\mathbf{0.287}$--$\mathbf{0.324}$}\\
$0.90$ & \rev{$4.9\%$} & $0.198$ & \rev{$7.1\%$} & $0.265$ & \rev{$4.8$--$5.5\%$} & \rev{$\mathbf{0.162}$--$\mathbf{0.198}$}\\
\bottomrule
\end{tabular}
\end{table}

\textbf{The result carries over to a second benchmark.} Neither HERBench nor TVBench is part of the training data, and Table~\ref{tab:transfer} shows both sides of the result carrying over to TVBench. \rev{Every run lowers the TVBench tax, by $23$ to $92\%$ (mean $64\%$), at an accuracy cost of $0.66$ to $1.42$ points.}

\begin{table}[!ht]
\centering\small
\caption{Untreated and RMA checkpoints at $1200$ steps on HERBench and TVBench. Accuracy cost is in points. \rev{RMA values are over four runs, listed in the same run order on both benchmarks.}}
\label{tab:transfer}
\begin{tabular}{lcc}
\toprule
$1200$-step checkpoints & HERBench & TVBench\\
\midrule
untreated, paired TAX & $+3.26$ & $+1.05$\\
RMA, paired TAX & \rev{$+0.16$ to $+1.38$} & \rev{$+0.09$ to $+0.81$}\\
removed & \rev{$95/58/58/79\%$ (mean $73\%$)} & \rev{$92/63/23/77\%$ (mean $64\%$)}\\
accuracy cost of RMA & \rev{$0.20$ to $1.40$} & \rev{$0.66$ to $1.42$}\\
\bottomrule
\end{tabular}
\end{table}

\subsection{Can the reward control confidence inflation?}\label{sec:reward}
A natural alternative to RMA is to control confidence indirectly through the reward, by penalizing confident wrong rollouts. For a prompt with group accuracy $p_q$ and rollout $o_i$ with sequence confidence $c_i$, the reward becomes
\begin{equation}
r_i = R_{\text{correctness}}(o_i) - \lambda\, g\, \mathbf{1}[\text{wrong}_i]\, c_i ,
\end{equation}
where $\lambda$ is the reward penalty strength and the gate $g$ takes the same value for every rollout in a group, $g{=}1{-}p_q$ for the gated penalty and $g{=}1$ for the ungated one. The family varies in the strength and placement of the penalty, the gate, and the confidence proxy $c$. Lemma~\ref{lem:decomp} (\S\ref{app:lemma}) shows that only the part of the penalty that ranks wrong rollouts by confidence adds anything beyond the correctness reward, and it predicted before training that the gate would leave this part too small to matter.

\textbf{None of the reward-side interventions produced a reliable and reproducible reduction.} All share data, training seed, steps, learning rate, KL coefficient and GPU count (Table~\ref{tab:levers}). Individual runs do move the readout. The ungated penalty lowered the tax by $0.93$ in one run, but its three runs span $-0.93$ to $+0.45$ (\S\ref{app:reward}).

\begin{table}[!ht]
\centering\small
\caption{The seven reward-side interventions, grouped by what they vary. Outcomes are read against the run-to-run variability scale of about $0.6$, and Table~\ref{tab:rewardresults} gives the numbers.}
\label{tab:levers}
\begin{tabular}{llc}
\toprule
lever & intervention  & outcome\\
\midrule
gate      & difficulty-gated        & no effect, as the lemma predicts\\
gate      & ungated                 & acts, but relief misses the reward's own target\\
placement & shuffled-evidence       & small relief, moved to other types\\
placement & reward-scaled           & slightly raises the tax\\
placement & evidence-dependent      & tracks the target, does not replicate\\
proxy     & answer-span             & no effect at either strength\\
strength  & adaptive multiplier     & multiplier drifts, no fixed strength\\
\bottomrule
\end{tabular}
\end{table}

\textbf{A published calibration objective overshoots early and stalls later.} We port the RLCR objective to the readout, adding a Brier term \citep{rlcr} on the readout confidence, $\gamma\,(c_\theta - \mathbf{1}[\hat y_\theta = y])^2$, on every item. At $300$ steps two runs give $-0.29$ and $-0.20$ ($t{=}-3.62$ and $t{=}-2.80$), so the model ends up less confident than its SFT reference, because a Brier target of $0$ or $1$ gives no stopping point while $m_{\text{ref}}$ gives RMA one. At $1200$ steps the same term leaves $+3.12$, a $4\%$ removal. This is an adaptation, not a reproduction of \citet{rlcr}. \rev{Its coefficient $\gamma{=}0.45$ was set once before training to match the magnitude of the RMA penalty on stored logits, and it was not tuned on any reported metric.}

\textbf{Two kinds of run-to-run variability.} Re-running the untreated baseline changes the tax by only $+0.07$ ($t{=}1.08$, n.s.), and we call this the baseline re-run difference. Runs with a penalty vary far more. The three runs of the ungated penalty give $-0.93$, $-0.33$ and $+0.45$, so two runs of the same configuration differ by at least $0.59$. We call this smallest difference, about $0.6$, the run-to-run variability scale and read every intervention effect against it. With three runs, a two-sample $t$-test has power below $20\%$ for an effect of one run-to-run standard deviation, so several null verdicts are failures of power. One source of variance can be removed. The trainer passed no seed to the rollout sampler, and supplying one reduces the baseline re-run difference from $+0.07$ to $+0.01$ ($t{=}0.23$). Without that control, a single-run comparison at this effect size is not interpretable.

\subsection{Post-hoc calibrators}\label{sec:posthoc}
Correction after training meets the same limit from the other side.  Among calibrators whose parameters are shared across question types, the more parameters a calibrator has, the more of the tax it keeps (Table~\ref{tab:posthoc}). Per-type temperature keeps slightly less of the tax than rescaling by $\bar t$ ($35.4\%$ against $37.6\%$), but it needs labels and question-type annotations, while $\bar t$ needs neither.

\begin{table}[!ht]
\centering\small
\caption{Post-hoc corrections on our $300$-step untreated checkpoint, fitted on one half of the items
and evaluated on the other, two folds averaged. ``Tax kept'' is the fraction of the paired tax that
survives, so lower is better. Among the calibrators whose parameters are shared across types, the more free parameters a calibrator has, the more tax it keeps. The oracle uses the true per-item $t(x)$ and is not
available in practice.}
\label{tab:posthoc}
\begin{tabular}{lcccc}
\toprule
correction & free params & needs labels & tax kept & accuracy\\
\midrule
none & $-$ & $-$ & $100\%$ & $0.354$\\
\midrule
per-type temperature & $12$ & yes & $35.4\%$ & unchanged\\
global temperature ($T{=}2.15$) & $1$ & yes & $52.5\%$ & unchanged\\
bias $+$ temperature & $6$ & yes & $59.4\%$ & $0.350$\\
vector scaling & $10$ & yes & $61.3\%$ & $0.350$\\
matrix scaling & $30$ & yes & $61.9\%$ & $0.341$\\
\midrule
\textbf{rescaling by $\bar t$ (ours)} & $1$ & \textbf{no} & $\mathbf{37.6\%}$ & \textbf{unchanged}\\
oracle per-item $t(x)$ & $-$ & no & $26.0\%$ & unchanged\\
\bottomrule
\end{tabular}
\end{table}

\begin{revblock}
\textbf{Temperature scaling confirms the scale account, and RMA removes what it leaves.} We fit a single temperature on labeled held-out items by $2$-fold cross-fitting. Since one temperature can only undo a shared rescaling, this directly tests our mechanism. It removes about $88\%$ of the tax and brings every checkpoint to nearly the same ECE, Brier and NLL (Table~\ref{tab:ts1200}), so aggregate metrics can no longer tell the checkpoints apart, but our paired estimator still can. With TS applied, untreated RL and the RLCR-style objective keep about $+0.4$ pp, while RMA with TS stays within $0.2$ pp of zero in all four runs. With TS applied, the RMA runs therefore sit closer to their reference than untreated RL does, and RMA needs no held-out calibration set to do so. Part of what untreated RL keeps after TS may reflect its small accuracy gain over SFT rather than excess confidence, since a more accurate model is expected to be somewhat more confident on the items it still gets wrong, and we do not separate the two here.

\begin{table}[!ht]
\centering\small
\caption{Tuned temperature scaling (TS) at $1200$ steps on all $2000$ HERBench items (spaced readout, $2$-fold cross-fitting). Arrows mark the better direction, and bold marks the paired tax closest to zero. The last column applies TS to both the SFT reference and the checkpoint. RMA values are ranges over four runs. ECE after TS changes by up to about $0.005$ with the random fold split.}
\label{tab:ts1200}
\setlength{\tabcolsep}{3pt}
\resizebox{\linewidth}{!}{%
\begin{tabular}{lcccccccc}
\toprule
& \multicolumn{2}{c}{ECE $\downarrow$} & \multicolumn{2}{c}{Brier $\downarrow$} & \multicolumn{2}{c}{NLL $\downarrow$} & \multicolumn{2}{c}{paired TAX (pp) $\to 0$}\\
\cmidrule(lr){2-3}\cmidrule(lr){4-5}\cmidrule(lr){6-7}\cmidrule(lr){8-9}
& raw & TS & raw & TS & raw & TS & raw & TS on both\\
\midrule
SFT reference & $0.140$ & $0.042$ & $0.776$ & $0.745$ & $1.602$ & $1.496$ & $-$ & $-$\\
RL, untreated & $0.166$ & $0.023$ & $0.789$ & $0.744$ & $1.646$ & $1.493$ & $+3.26$ & $+0.39$\\
RLCR-style Brier & $0.165$ & $0.028$ & $0.790$ & $0.744$ & $1.645$ & $1.494$ & $+3.12$ & $+0.37$\\
RMA (4 runs) & $0.138$--$0.159$ & $0.026$--$0.035$ & $0.777$--$0.785$ & $0.745$--$0.747$ & $1.604$--$1.629$ & $1.495$--$1.500$ & $\mathbf{+0.16}$--$\mathbf{1.38}$ & $\mathbf{-0.12}$--$\mathbf{0.20}$\\
\bottomrule
\end{tabular}}
\end{table}
\end{revblock}

\section{Related work}
RLVR is known to erode calibration in text reasoning \citep{bereket2025}. \rev{RL-induced overconfidence is also reported for large language models in general \citep{gpt4}, and CARL \citep{carl} counters it in text decision-making tasks with a calibration-aware RL objective that directly adjusts the probability of the decision token. RMA instead anchors the readout margin to the frozen reference and needs no calibration target.} RLCR adds a Brier term to the correctness reward \citep{rlcr}, CAPO analyzes advantages that ignore uncertainty \citep{capo}, and DCPO separates the confidence tokens from the reasoning tokens \citep{dcpo}. All three supervise a \emph{verbalized} confidence, while we measure the readout the model already has. Post-hoc temperature scaling and its extensions \citep{guo2017} overfit as their parameters grow, logit normalization \citep{logitnorm2022,cattelan2023} targets the growth of logit norms, and the risk-coverage view of confidence comes from selective prediction \citep{elyaniv2010,geifman2017}. How well confidence tracks correctness depends on how it is read out \citep{kadavath2022,lin2022,tian2023,chhikara2025}, answers often do not change when the visual evidence is removed or replaced \citep{zafar2026}, and correctness-only RL has been argued to reinforce temporal shortcuts in video \citep{crpo}.

A separate line of work calibrates a post-trained language model against its pre-trained counterpart without labels. DACA fits a temperature by aligning the confidence of the two models on the examples where their predictions agree \citep{daca}, later work adds an alignment of intermediate layers \citep{dualalign} or assigns graded weights to the disagreement examples \citep{supportcal}, BaseCal scores the output of the post-trained model with the base model \citep{basecal}, and \citet{kong2026} replace the temperature with a projection onto the predictors that are mutually calibrated with the reference. These methods are evaluated on text models and aim at calibration against labels under the assumption that the reference is well calibrated. Our reference-matched rescaling (\S\ref{sec:tbar}) belongs to the same family, since it also takes the checkpoint before RL as a label-free reference. It differs in that its scale is the closed-form mean of a per-item rescaling, and in that we study the increment that RL adds on shared failures in video models. We do not compare against these methods here.

\section{Conclusion}
Video RL post-training increases confidence on shared failures even when the predicted answer does not change. Much of this increase has the form of an item-dependent rescaling of the option logits. Standard rank-based metrics such as AUROC change little, yet fixed confidence thresholds admit more incorrect answers. RMA directly constrains the readout margin during training and removes most of the observed confidence increase in all four runs. A simpler, label-free global rescaling also produces a substantial reduction without a loss in accuracy. The relative advantage of RMA depends on how effectively it controls item-level deviations in confidence and preserves accuracy across tasks and decoding settings. The results also reveal substantial run-to-run variability, which should be taken into account when calibration interventions are evaluated.

\subsection*{AI use statement}

We used generative AI tools as a coding and writing assistant, to refactor analysis and training code, edit the paper, and read related work. All experimental designs, hypotheses, and interpretations are the authors'. We take responsibility for the final content of this work, including all
text, claims and artifacts.

\subsection*{Reproducibility statement}

The paired estimator, the readout probe and its robustness check, the full training configuration for each intervention, and
the protocol for fixing the rollout seed are specified in the appendix. All
checkpoints used in \S\ref{sec:core} to \S\ref{sec:broad} are public. The training study uses one public training set and one
public SFT checkpoint, and every checkpoint from \S\ref{sec:structure} onward is trained from them with the configuration of \S\ref{app:training}.

\bibliography{refs}

@article{videor1,
  title={{Video-R1:} Reinforcing Video Reasoning in {MLLMs}},
  author={Feng, Kaituo and Gong, Kaixiong and Li, Bohao and Guo, Zonghao and Wang, Yibing and Peng, Tianshuo and Wu, Junfei and Zhang, Xiaoying and Wang, Benyou and Yue, Xiangyu},
  journal={arXiv preprint arXiv:2503.21776},
  year={2025}
}

@article{qwen25vl,
  title={{Qwen2.5-VL} Technical Report},
  author={Bai, Shuai and Chen, Keqin and Liu, Xuejing and Wang, Jialin and Ge, Wenbin and others},
  journal={arXiv preprint arXiv:2502.13923},
  year={2025}
}

@article{openo3,
  title={{Open-o3} Video: Grounded Video Reasoning with Explicit Spatio-Temporal Evidence},
  author={Meng, Jiahao and Li, Xiangtai and Wang, Haochen and Tan, Yue and Zhang, Tao and Kong, Lingdong and Tong, Yunhai and Wang, Anran and Teng, Zhiyang and Wang, Yujing and Wang, Zhuochen},
  journal={arXiv preprint arXiv:2510.20579},
  year={2025}
}

@article{internvl35,
  title={{InternVL3.5:} Advancing Open-Source Multimodal Models in Versatility, Reasoning, and Efficiency},
  author={Wang, Weiyun and others},
  journal={arXiv preprint arXiv:2508.18265},
  year={2025},
}

@inproceedings{nextqa,
  title={{NExT-QA:} Next Phase of Question-Answering to Explaining Temporal Actions},
  author={Xiao, Junbin and Shang, Xindi and Yao, Angela and Chua, Tat-Seng},
  booktitle={CVPR},
  year={2021}
}

@article{tvbench,
  title={{TVBench:} Redesigning Video-Language Evaluation},
  author={Cores, Daniel and Dorkenwald, Michael and Mucientes, Manuel and Snoek, Cees G. M. and Asano, Yuki M.},
  journal={arXiv preprint arXiv:2410.07752},
  year={2024}
}

@article{herbench,
  title={{HERBench:} A Benchmark for Multi-Evidence Integration in Video Question Answering},
  author={Ben-Ami, Dan and Serussi, Gabriele and Cohen, Kobi and Baskin, Chaim},
  journal={arXiv preprint arXiv:2512.14870},
  year={2025}
}

@article{lambert2024tulu3,
  title={T{\"u}lu 3: Pushing Frontiers in Open Language Model Post-Training},
  author={Lambert, Nathan and Morrison, Jacob and Pyatkin, Valentina and Huang, Shengyi and
          Ivison, Hamish and Brahman, Faeze and Miranda, Lester James V. and Liu, Alisa and
          Dziri, Nouha and others},
  journal={arXiv preprint arXiv:2411.15124},
  year={2024}
}

@article{grpo,
  title={{DeepSeekMath:} Pushing the Limits of Mathematical Reasoning in Open Language Models},
  author={Shao, Zhihong and Wang, Peiyi and Zhu, Qihao and Xu, Runxin and Song, Junxiao and Bi, Xiao and Zhang, Haowei and Zhang, Mingchuan and Li, Y. K. and Wu, Y. and Guo, Daya},
  journal={arXiv preprint arXiv:2402.03300},
  year={2024}
}

@article{gspo,
  title={Group Sequence Policy Optimization},
  author={Zheng, Chujie and others},
  journal={arXiv preprint arXiv:2507.18071},
  year={2025},
}

@article{rlcr,
  title={Beyond Binary Rewards: Training {LMs} to Reason About Their Uncertainty},
  author={Damani, Mehul and Puri, Isha and Slocum, Stewart and Shenfeld, Idan and Choshen, Leshem and Kim, Yoon and Andreas, Jacob},
  journal={arXiv preprint arXiv:2507.16806},
  year={2025}
}

@article{bereket2025,
  title={Uncalibrated Reasoning: {GRPO} Induces Overconfidence for Stochastic Outcomes},
  author={Bereket, Michael and Leskovec, Jure},
  journal={arXiv preprint arXiv:2508.11800},
  year={2025}
}

@article{dcpo,
  title={Decoupling Reasoning and Confidence: Resurrecting Calibration in Reinforcement Learning from Verifiable Rewards},
  author={Ma, Zhengzhao and Wen, Xueru and Cao, Boxi and Lu, Yaojie and Lin, Hongyu and Yang, Jinglin and He, Min and Han, Xianpei and Sun, Le},
  journal={arXiv preprint arXiv:2603.09117},
  year={2026}
}

@article{capo,
  title={Calibration-Aware Policy Optimization for Reasoning {LLMs}},
  author={Wang, Ziqi and Lou, Xingzhou and Wu, Meiqi and Wen, Zhengqi and Zhang, Junge},
  journal={arXiv preprint arXiv:2604.12632},
  year={2026}
}

@article{c2gspg,
  title={{C$^2$GSPG:} Confidence-Calibrated Group Sequence Policy Gradient towards Self-Aware Reasoning},
  author={Liu, Haotian and Wang, Shuo and Xu, Hongteng},
  journal={arXiv preprint arXiv:2509.23129},
  year={2025}
}

@article{deepseekr1,
  title={{DeepSeek-R1:} Incentivizing Reasoning Capability in {LLMs} via Reinforcement Learning},
  author={Guo, Daya and Yang, Dejian and Zhang, Haowei and Song, Junxiao and Zhang, Ruoyu and Xu, Runxin and Zhu, Qihao and Ma, Shirong and Wang, Peiyi and Bi, Xiao and others},
  journal={arXiv preprint arXiv:2501.12948}, year={2025}
}

@article{videochatr1,
  title={{VideoChat-R1:} Enhancing Spatio-Temporal Perception via Reinforcement Fine-Tuning},
  author={Li, Xinhao and Yan, Ziang and Meng, Desen and Dong, Lu and Zeng, Xiangyu and He, Yinan and Wang, Yali and Qiao, Yu and Wang, Yi and Wang, Limin},
  journal={arXiv preprint arXiv:2504.06958}, year={2025}
}

@article{timer1,
  title={{Time-R1:} Post-Training Large Vision Language Model for Temporal Video Grounding},
  author={Wang, Ye and Wang, Ziheng and Xu, Boshen and Du, Yang and Lin, Kejun and Xiao, Zihan and Yue, Zihao and Ju, Jianzhong and Zhang, Liang and Yang, Dingyi and others},
  journal={arXiv preprint arXiv:2503.13377}, year={2025}
}

@article{spacer,
  title={{SpaceR:} Reinforcing {MLLMs} in Video Spatial Reasoning},
  author={Ouyang, Kun and Liu, Yuanxin and Wu, Haoning and Liu, Yi and Zhou, Hao and Zhou, Jie and Meng, Fandong and Sun, Xu},
  journal={arXiv preprint arXiv:2504.01805}, year={2025}
}

@article{sophiavl,
  title={{SophiaVL-R1:} Reinforcing {MLLMs} Reasoning with Thinking Reward},
  author={Fan, Kaixuan and Feng, Kaituo and Lyu, Haoming and Zhou, Dongzhan and Yue, Xiangyu},
  journal={arXiv preprint arXiv:2505.17018}, year={2025}
}

@article{rlvideollm,
  title={Reinforcement Learning Tuning for {VideoLLMs:} Reward Design and Data Efficiency},
  author={Li, Hongyu and Han, Songhao and Liao, Yue and Luo, Junfeng and Gao, Jialin and Yan, Shuicheng and Liu, Si},
  journal={arXiv preprint arXiv:2506.01908}, year={2025}
}

@article{crpo,
  title={Learning Spatiotemporal Sensitivity in Video {LLMs} via Counterfactual Reinforcement Learning},
  author={Du, Dazhao and Liu, Jian and Qin, Jialong and Han, Tao and Gu, Bohai and Zhu, Fangqi and Zhang, Yujia and Liu, Eric and Chen, Xi and Guo, Song},
  journal={arXiv preprint arXiv:2605.21988}, year={2026}
}

@inproceedings{mvbench,
  title={{MVBench:} A Comprehensive Multi-modal Video Understanding Benchmark},
  author={Li, Kunchang and Wang, Yali and He, Yinan and Li, Yizhuo and Wang, Yi and Liu, Yi and Wang, Zun and Xu, Jilan and Chen, Guo and Luo, Ping and others},
  booktitle={CVPR}, pages={22195--22206}, year={2024}
}

@inproceedings{buch2022,
  title={Revisiting the ``Video'' in Video-Language Understanding},
  author={Buch, Shyamal and Eyzaguirre, Crist{\'o}bal and Gaidon, Adrien and Wu, Jiajun and Fei-Fei, Li and Niebles, Juan Carlos},
  booktitle={CVPR}, pages={2917--2927}, year={2022}
}

@inproceedings{lei2023,
  title={Revealing Single Frame Bias for Video-and-Language Learning},
  author={Lei, Jie and Berg, Tamara L. and Bansal, Mohit},
  booktitle={Proceedings of the 61st Annual Meeting of the Association for Computational Linguistics}, pages={487--507}, year={2023}
}

@article{vdg,
  title={Accuracy Without Grounding: Diagnosing Visual Dependency Dissociation in Video {LLM} Benchmarks},
  author={Lee, Jae Joong},
  journal={arXiv preprint arXiv:2607.13305},
  note={Accepted, ACM Multimedia 2026}, year={2026}
}

@inproceedings{guo2017,
  title={On Calibration of Modern Neural Networks},
  author={Guo, Chuan and Pleiss, Geoff and Sun, Yu and Weinberger, Kilian Q.},
  booktitle={ICML}, year={2017}
}

@inproceedings{naeini2015,
  title={Obtaining Well Calibrated Probabilities Using Bayesian Binning},
  author={Naeini, Mahdi Pakdaman and Cooper, Gregory F. and Hauskrecht, Milos},
  booktitle={AAAI}, year={2015}
}

@article{brier1950,
  title={Verification of Forecasts Expressed in Terms of Probability},
  author={Brier, Glenn W.},
  journal={Monthly Weather Review}, volume={78}, number={1}, pages={1--3}, year={1950}
}

@article{degroot1983,
  title={The Comparison and Evaluation of Forecasters},
  author={DeGroot, Morris H. and Fienberg, Stephen E.},
  journal={Journal of the Royal Statistical Society: Series D (The Statistician)},
  volume={32}, number={1-2}, pages={12--22}, year={1983}
}

@article{lichtenstein1977,
  title={Do Those Who Know More Also Know More About How Much They Know?},
  author={Lichtenstein, Sarah and Fischhoff, Baruch},
  journal={Organizational Behavior and Human Performance},
  volume={20}, number={2}, pages={159--183}, year={1977}
}

@article{kadavath2022,
  title={Language Models (Mostly) Know What They Know},
  author={Kadavath, Saurav and Conerly, Tom and Askell, Amanda and Henighan, Tom and Drain, Dawn and Perez, Ethan and others},
  journal={arXiv preprint arXiv:2207.05221}, year={2022}
}

@article{lin2022,
  title={Teaching Models to Express Their Uncertainty in Words},
  author={Lin, Stephanie and Hilton, Jacob and Evans, Owain},
  journal={Transactions on Machine Learning Research}, year={2022}
}

@inproceedings{tian2023,
  title={Just Ask for Calibration: Strategies for Eliciting Calibrated Confidence Scores from Language Models Fine-Tuned with Human Feedback},
  author={Tian, Katherine and Mitchell, Eric and Zhou, Allan and Sharma, Archit and Rafailov, Rafael and Yao, Huaxiu and Finn, Chelsea and Manning, Christopher D.},
  booktitle={EMNLP}, pages={5433--5442}, year={2023}
}

@inproceedings{sayself,
  title={{SaySelf:} Teaching {LLMs} to Express Confidence with Self-Reflective Rationales},
  author={Xu, Tianyang and Wu, Shujin and Diao, Shizhe and Liu, Xiaoze and Wang, Xingyao and Chen, Yangyi and Gao, Jing},
  booktitle={EMNLP}, pages={5985--5998}, year={2024}
}

@article{chhikara2025,
  title={Mind the Confidence Gap: Overconfidence, Calibration, and Distractor Effects in Large Language Models},
  author={Chhikara, Prateek},
  journal={arXiv preprint arXiv:2502.11028}, year={2025}
}

@article{elyaniv2010,
  title={On the Foundations of Noise-Free Selective Classification},
  author={El-Yaniv, Ran and Wiener, Yair},
  journal={Journal of Machine Learning Research}, volume={11}, pages={1605--1641}, year={2010}
}

@inproceedings{geifman2017,
  title={Selective Classification for Deep Neural Networks},
  author={Geifman, Yonatan and El-Yaniv, Ran},
  booktitle={NeurIPS}, year={2017}
}

@article{cattelan2023,
  title={How to fix a broken confidence estimator: Evaluating post-hoc methods for selective classification with deep neural networks},
  author={Cattelan, Lu\'is Felipe and Silva, Danilo},
  journal={arXiv preprint arXiv:2305.15508},
  year={2023}
}

@inproceedings{logitnorm2022,
  title={Mitigating neural network overconfidence with logit normalization},
  author={Wei, Hongxin and Xie, Renchunzi and Cheng, Hao and Feng, Lei and An, Bo and Li, Yixuan},
  booktitle={ICML},
  year={2022}
}

@inproceedings{lacombe2025,
  title={Don't Think Twice! Over-Reasoning Impairs Confidence Calibration},
  author={Lacombe, Romain and Wu, Kerrie and Dilworth, Eddie},
  booktitle={ICML 2025 Workshop on Reliable and Responsible Foundation Models},
  year={2025}
}

@article{guan2025,
  title={Beware of Reasoning Overconfidence: Pitfalls in the Reasoning Process
         for Multi-solution Tasks},
  author={Guan, Jiannan and Chen, Qiguang and Qin, Libo and Peng, Dengyun and
          Liu, Jinhao and Huo, Liangyu and Xie, Jian and Che, Wanxiang},
  journal={arXiv preprint arXiv:2512.01725},
  year={2025}
}

@article{lamparth2026,
  title={Reward Bias Substitution: Single-Axis Bias Mitigations Redirect
         Optimization Pressure},
  author={Lamparth, Max and Fein, Daniel and Haupt, Andreas and
          Hussing, Marcel and Kochenderfer, Mykel J.},
  journal={arXiv preprint arXiv:2605.27996},
  year={2026}
}

@article{zafar2026,
  title={Beyond accuracy: Evaluating visual grounding in multimodal medical reasoning},
  author={Zafar, Anas and Murali, Leema Krishna and Vashist, Ashish},
  journal={arXiv preprint arXiv:2603.03437},
  year={2026}
}

@inproceedings{zheng2024mcq,
  title={Large Language Models Are Not Robust Multiple Choice Selectors},
  author={Zheng, Chujie and Zhou, Hao and Meng, Fandong and Zhou, Jie and Huang, Minlie},
  booktitle={ICLR},
  year={2024}
}

@inproceedings{pezeshkpour2024,
  title={Large Language Models Sensitivity to The Order of Options in Multiple-Choice Questions},
  author={Pezeshkpour, Pouya and Hruschka, Estevam},
  booktitle={Findings of NAACL},
  year={2024}
}

@inproceedings{robinson2023,
  title={Leveraging Large Language Models for Multiple Choice Question Answering},
  author={Robinson, Joshua and Wingate, David},
  booktitle={ICLR},
  year={2023}
}

@article{cui2025entropy,
  title={The Entropy Mechanism of Reinforcement Learning for Reasoning Language Models},
  author={Cui, Ganqu and Zhang, Yuchen and Chen, Jiacheng and Yuan, Lifan and Wang, Zhi and Zuo, Yuxin and Li, Haozhan and Fan, Yuchen and Chen, Huayu and Chen, Weize and others},
  journal={arXiv preprint arXiv:2505.22617},
  year={2025}
}

@article{yue2025,
  title={Does Reinforcement Learning Really Incentivize Reasoning Capacity in {LLMs} Beyond the Base Model?},
  author={Yue, Yang and Chen, Zhiqi and Lu, Rui and Zhao, Andrew and Wang, Zhaokai and Yue, Yang and Song, Shiji and Huang, Gao},
  journal={arXiv preprint arXiv:2504.13837},
  year={2025}
}

@article{liu2025drgrpo,
  title={Understanding {R1-Zero}-Like Training: A Critical Perspective},
  author={Liu, Zichen and Chen, Changyu and Li, Wenjun and Qi, Penghui and Pang, Tianyu and Du, Chao and Lee, Wee Sun and Lin, Min},
  journal={arXiv preprint arXiv:2503.20783},
  year={2025}
}

@article{dersimonian1986,
  title={Meta-analysis in clinical trials},
  author={DerSimonian, Rebecca and Laird, Nan},
  journal={Controlled Clinical Trials},
  volume={7},
  number={3},
  pages={177--188},
  year={1986}
}

@article{lens2025,
  title={Don't Waste Mistakes: Leveraging Negative {RL}-Groups via Confidence Reweighting},
  author={Feng, Yunzhen and Jain, Parag and Hartshorn, Anthony and Duan, Yaqi and Kempe, Julia},
  journal={arXiv preprint arXiv:2510.08696},
  year={2025}
}

@article{gpt4,
  title={{GPT-4} Technical Report},
  author={{OpenAI}},
  journal={arXiv preprint arXiv:2303.08774},
  year={2023}
}

@article{carl,
  title={Balancing Classification and Calibration Performance in Decision-Making {LLMs} via Calibration Aware Reinforcement Learning},
  author={Yaldiz, Duygu Nur and Spiliopoulou, Evangelia and Qi, Zheng and Varia, Siddharth and Doss, Srikanth and Pappas, Nikolaos},
  journal={arXiv preprint arXiv:2601.13284},
  year={2026}
}

@article{mcnemar1947,
  title={Note on the sampling error of the difference between correlated proportions or percentages},
  author={McNemar, Quinn},
  journal={Psychometrika},
  volume={12},
  number={2},
  pages={153--157},
  year={1947}
}

@article{daca,
  title={Your Pre-trained {LLM} is Secretly an Unsupervised Confidence Calibrator},
  author={Luo, Beier and Wang, Shuoyuan and Li, Sharon and Wei, Hongxin},
  journal={arXiv preprint arXiv:2505.16690},
  year={2025}
}

@article{dualalign,
  title={Unlocking the Pre-Trained Model as a Dual-Alignment Calibrator for Post-Trained {LLMs}},
  author={Luo, Beier and Wang, Cheng and Wei, Hongxin and Li, Sharon and Du, Xuefeng},
  journal={arXiv preprint arXiv:2601.04277},
  year={2026}
}

@article{supportcal,
  title={{SupportCal}: Label-Free Calibration of Post-Trained {LLMs} via Reference Support and Corroboration},
  author={Luo, Linhan and Lin, Lequan and Shi, Dai and Chen, Feng and Hern{\'a}ndez-Lobato, Jos{\'e} Miguel and Gao, Junbin},
  journal={arXiv preprint arXiv:2609.24303},
  year={2026}
}

@article{basecal,
  title={{BaseCal}: Unsupervised Confidence Calibration via Base Model Signals},
  author={Tan, Hexiang and Yang, Wanli and Zhang, Junwei and Chen, Xin and Tang, Rui and Su, Du and Wang, Jingang and Wang, Yuanzhuo and Sun, Fei and Cheng, Xueqi},
  journal={arXiv preprint arXiv:2601.03042},
  year={2026}
}

@article{kong2026,
  title={Calibration without Ground Truth},
  author={Kong, Yuqing and Song, Mingyu and Wang, Yizhou and Wu, Yifan},
  journal={arXiv preprint arXiv:2601.19862},
  year={2026}
}
\bibliographystyle{iclr2027_conference}

\clearpage
\appendix
\renewcommand{\topfraction}{0.9}\renewcommand{\bottomfraction}{0.8}\renewcommand{\textfraction}{0.05}\renewcommand{\floatpagefraction}{0.85}\setcounter{topnumber}{4}\setcounter{bottomnumber}{3}\setcounter{totalnumber}{6}

\FloatBarrier
\section{Additional material from the main text}\label{app:extra_all}

\subsection{Training configuration}\label{app:training}
Every checkpoint we train starts from the public Video-R1 SFT checkpoint and uses the public Video-R1 training set with T-GRPO \citep{videor1}, a variant of GRPO \citep{grpo,deepseekr1}. We use the Video-R1 recipe because both of its stages are released. Table~\ref{tab:hparams} lists the configuration, which is shared by every run, and every intervention changes only its own penalty term. \rev{With $m$ the top-1 minus top-2 option-logit margin, the implemented objective is
\begin{align*}
\mathcal{L} = \mathcal{L}_{\text{GRPO}} &+ \beta_1\,\mathbf{1}[\hat y_{\text{ref}} = y]\,|m_\theta - m_{\text{ref}}|\\
&+ \beta_2\,\mathbf{1}[\hat y_{\text{ref}} = y \wedge \hat y_\theta \neq y]\,\mathrm{CE}(\pi_\theta, y),
\end{align*}
with $\beta_1 = 0.45$, $\beta_2 = 0.10$, and the cross-entropy computed over the softmax of the option-letter logits. Retraining without the second term for $1200$ steps removes $66\%$, $75\%$, $43\%$ and $52\%$ of the tax on the spaced readout, the emitted readout, TVBench and CoT, inside the range of the four full runs except under CoT, where it is slightly above. As this ablation is a single run, we do not rule out a small contribution from the auxiliary term (\S\ref{app:aux}). Algorithm~\ref{alg:rma} gives one training step.} Unless stated otherwise the rollout sampler receives no seed. Where we fix it, the same seed is passed to the rollout sampler of both runs being compared, so both runs draw from the same random numbers.

\begin{revblock}
\begin{algorithm}[h]
\caption{One RMA training step (video $v$, question $q$, options $\mathcal{O}$, answer $y$).}
\label{alg:rma}
\begin{algorithmic}[1]
\State Sample $G$ rollouts from $\pi_\theta$ with CoT, score them with the verifier, and compute $\mathcal{L}_{\text{GRPO}}$ with the KL term to $\pi_{\text{ref}}$
\State Run one forward pass of $\pi_\theta$ and of the frozen $\pi_{\text{ref}}$ on $(v, q, \mathcal{O})$ without CoT, and read the logits $z_\theta, z_{\text{ref}}$ of the option-letter tokens at the answer position
\State $\hat y_\theta \gets \arg\max z_\theta$, \quad $\hat y_{\text{ref}} \gets \arg\max z_{\text{ref}}$
\State $m_\theta \gets z_{\theta,(1)} - z_{\theta,(2)}$, \quad $m_{\text{ref}} \gets z_{\text{ref},(1)} - z_{\text{ref},(2)}$ \Comment{top-1 minus top-2 margin}
\State $\mathcal{L} \gets \mathcal{L}_{\text{GRPO}}$
\If{$\hat y_{\text{ref}} = y$}
  \State $\mathcal{L} \gets \mathcal{L} + \beta_1\,|m_\theta - \texttt{stopgrad}(m_{\text{ref}})|$
  \If{$\hat y_\theta \neq y$}
    \State $\mathcal{L} \gets \mathcal{L} + \beta_2\,\mathrm{CE}(\mathrm{softmax}(z_\theta), y)$ \Comment{auxiliary term, \S\ref{app:aux}}
  \EndIf
\EndIf
\State Update $\theta$ with $\nabla_\theta \mathcal{L}$
\end{algorithmic}
\end{algorithm}
\end{revblock}

\begin{table}[h]
\centering\small
\caption{Training configuration shared by every run we trained.}
\label{tab:hparams}
\begin{tabular}{ll}
\toprule
setting & value\\
\midrule
initialization & public Video-R1 SFT checkpoint (Qwen2.5-VL-7B)\\
training data & public Video-R1 training set\\
algorithm & T-GRPO, KL coefficient $0.04$ to the SFT reference\\
optimizer & learning rate $10^{-6}$, cosine schedule, weight decay $0.01$, gradient clip $5$\\
batch & $1$ prompt per GPU, $4$ training GPUs, no gradient accumulation\\
rollouts & $8$ per prompt, temperature $1.0$, at most $768$ generated tokens\\
inputs & at most $224 \times 224$ pixels per frame, prompts up to $16{,}384$ tokens\\
steps & $300$ (about $7$ hours) or $1200$ (about $27$ hours)\\
hardware & five A100 GPUs, four for training and one for rollout generation\\
precision & bf16, DeepSpeed ZeRO-3, gradient checkpointing\\
RMA & $\beta{=}0.45$ unless stated, two-sided $\phi$, gated on reference-correct items\\
\rev{RMA auxiliary term} & \rev{cross-entropy weight $0.10$ (\S\ref{app:aux})}\\
\bottomrule
\end{tabular}
\end{table}

\subsection{Readout and confidence measurement}\label{app:readout2}
The size of the paired difference depends on which letter tokens index the restricted set, but its sign and significance do not (\S\ref{app:readout}). Absolute ECE \citep{naeini2015,guo2017} partly
reflects the $1/k$ floor against near-chance accuracy, so all inference rests on paired differences.
Proper-scoring and reliability conventions follow \citet{brier1950} and \citet{degroot1983}. Scoring a multiple-choice answer by the probability of its option letter follows \citet{robinson2023}. We do not use a verbalized confidence \citep{lin2022,sayself}, which these checkpoints were never trained to emit.

\textbf{Paired estimator.} The core set of Eq. 1 conditions on both checkpoints in the same way, so \rev{the paired difference controls for fixed item-level difficulty, including the hard-easy effect \citep{lichtenstein1977}. Conditioning on shared failures is itself related to difficulty, so effects tied to difficulty need not vanish entirely.} Unless noted, the public checkpoints are evaluated at $16$ frames and $448$ px.

\begin{table}[h]
\caption{Unpaired full-2000 HERBench aggregates for the four checkpoints (448 px). Accuracy is flat across INIT, SFT and RL, and aggregate ECE falls from INIT to SFT and then rises again. From SFT to RL the rank-based metrics barely move, with AUROC changing by less than a point and AURC (area under the risk-coverage curve, lower is better) essentially unchanged. Confidence on wrong answers is higher after RL than after SFT ($0.471$ to $0.509$) and higher still for OPEN-O3 ($0.556$). These unpaired means point the same way as the paired estimator.}
\label{tab:aggregates}
\centering\small
\begin{tabular}{lrrrrr}
\toprule
Checkpoint & Accuracy & ECE & AUROC & AURC & \makecell{Confidence\\on wrong} \\
\midrule
INIT (Qwen2.5-VL-7B) & $0.362$ & $0.203$ & $0.650$ & $0.493$ & $0.524$ \\
SFT (CoT)            & $0.351$ & $0.162$ & $0.674$ & $0.495$ & $0.471$ \\
RL (T-GRPO)          & $0.361$ & $0.191$ & $0.665$ & $0.492$ & $0.509$ \\
OPEN-O3 (GSPO)       & $0.374$ & $0.232$ & $0.676$ & $0.465$ & $0.556$ \\
\bottomrule
\end{tabular}
\end{table}

\FloatBarrier
\section{Diagnosis detail}\label{app:diagnosis}

\subsection{The tax is broad, and its shape does not follow difficulty}\label{app:broad}

Across all twelve HERBench types (Table~\ref{tab:types}), the tax is positive on eleven and significant on nine. It is largest on temporal shot ordering ($+11.75$, $t{=}15.64$) with action counting close behind ($+6.93$, $t{=}13.95$), and it is null on three types that are not the easiest. The ordering value is not what it appears to be, since \S\ref{sec:metaoption} shows that it is carried almost entirely by a meta-option present in that type, and every per-type reading below is stated on the items free of it.

\begin{table}[h]
\caption{Operating point for the public checkpoints (448 px), on the $1720$ items where SFT and RL emit
the same prediction, so accuracy is $0.375$ for both and every difference is confidence alone. ``auto''
is the fraction of items at or above the threshold $\tau$, and ``err'' is the error rate among them.}
\label{tab:threshold_public}
\centering\small
\begin{tabular}{lcccc}
\toprule
& \multicolumn{2}{c}{SFT} & \multicolumn{2}{c}{RL}\\
\cmidrule(lr){2-3}\cmidrule(lr){4-5}
$\tau$ & auto & err & auto & err\\
\midrule
$0.6$ & $31.3\%$ & $0.456$ & $42.7\%$ & $0.481$\\
$0.7$ & $19.0\%$ & $0.368$ & $26.8\%$ & $0.425$\\
$0.8$ & $11.4\%$ & $0.276$ & $18.1\%$ & $0.362$\\
$0.9$ & $5.9\%$  & $0.167$ & $9.0\%$  & $0.271$\\
\bottomrule
\end{tabular}
\end{table}

\begin{table}[h]
\caption{$\tax(\text{SFT}{\to}\text{RL})$ for each HERBench question type on the full 2000-item set,
sorted by $t$. The tax is positive on eleven of the twelve types and significant on nine of them. The
three null types are not the easiest ones, which is part of why difficulty does not explain the
pattern. Temporal shot ordering is the largest, but \S\ref{sec:metaoption} shows that this row is
carried almost entirely by a meta-option present in that type. Abbreviations are those used in Figure~\ref{fig:recipe}.}
\label{tab:types}
\centering\small
\begin{tabular}{llrr}
\toprule
Type & Abbr. & $\tax$ & $t$ \\
\midrule
Temporal Shot Ordering & TSO & $+11.75$ & $15.64$ \\
Action Counting & AC & $+6.93$ & $13.95$ \\
False-Action Memory & FAM & $+4.02$ & $8.08$ \\
Multi-Entities Grounding \& Localization & MEG & $+3.67$ & $7.78$ \\
Region-Localized People-Counting & RLP & $+4.07$ & $7.25$ \\
False-Object Memory & FOM & $+2.68$ & $3.90$ \\
Appearance-Grounded Localization & AGL & $+3.03$ & $3.35$ \\
Appearance-Grounded Behavior & AGB & $+4.02$ & $2.69$ \\
Scene-Verification \& Arrangement & SV & $+1.19$ & $2.55$ \\
Action-Sequence Integrity & ASI & $+0.53$ & $0.71$ (n.s.) \\
Multi-Person Duration & MPD & $+0.26$ & $0.57$ (n.s.) \\
Appearance-Grounded Attribute & AGA & $-1.53$ & $-0.82$ (n.s.) \\
\bottomrule
\end{tabular}
\end{table}

\textbf{Difficulty does not order the distribution.} In the item-level regression $\tax \sim p_{\text{gold}} + C(\text{qtype})$, where $p_{\text{gold}}$ is the probability the INIT checkpoint assigns to the gold option, adding continuous difficulty on top of type does nothing (nested $F(1,1207){=}2.25$, $p{=}0.13$), while adding type on top of difficulty is overwhelming ($F(11,1207){=}30.55$, $p{=}2.8 \times 10^{-57}$). Type explains about $145$ times more of the between-item variance than difficulty (semipartial $R^2$ of $0.217$ against $0.0015$). The same holds for OPEN-O3. Three other accounts also fail. A ceiling account fails because the null types have the \emph{lowest} baseline confidence. A floor account fails because all types share the same $0.2$ floor. An account based on the entropy collapse of RL training \citep{cui2025entropy} fails because the entropy of the predicted letter stays close to uniform. The type analysis is post hoc, but the two largest effects ($t{>}13$) survive any correction for twelve comparisons.

\subsection{Other difficulty accounts also fail}\label{sec:difficulty}
Stratifying by INIT correctness shows no significant gradient, with $+3.80$ ($t{=}17.15$, $n{=}1111$) on items INIT gets wrong and $+3.16$ ($t{=}4.90$, $n{=}109$) on items it gets right. Frame budget does not remove the effect either. The tax is slightly larger at $8$ frames than at $16$
on both benchmarks (Table~\ref{tab:cells}), so a smaller frame budget does not weaken it.

\begin{table}[!ht]
\centering\small
\caption{The paired tax in every benchmark $\times$ frame-budget cell for the public checkpoints, each on the full evaluation set at $448$ px. The effect is positive and significant in all four cells.}
\label{tab:cells}
\begin{tabular}{llcccc}
\toprule
benchmark & frames & TAX (pp) & $t$ & $n$ (both-wrong)  & $n$\\
\midrule
HERBench & 16 & $+3.74 \pm 0.21$ & $17.83$ & $1220$ & $2000$\\
HERBench & 8  & $+4.19 \pm 0.22$ & $18.90$ & $1220$ & $2000$\\
NExT-QA  & 16 & $+1.34 \pm 0.47$ & $2.86$  & $141$  & $800$\\
NExT-QA  & 8  & $+2.21 \pm 0.46$ & $4.81$  & $139$  & $800$\\
\bottomrule
\end{tabular}
\end{table}

\subsection{Where each recipe concentrates the cost}\label{sec:recipe}
\begin{figure}[h]
\centering
\includegraphics[width=.62\linewidth]{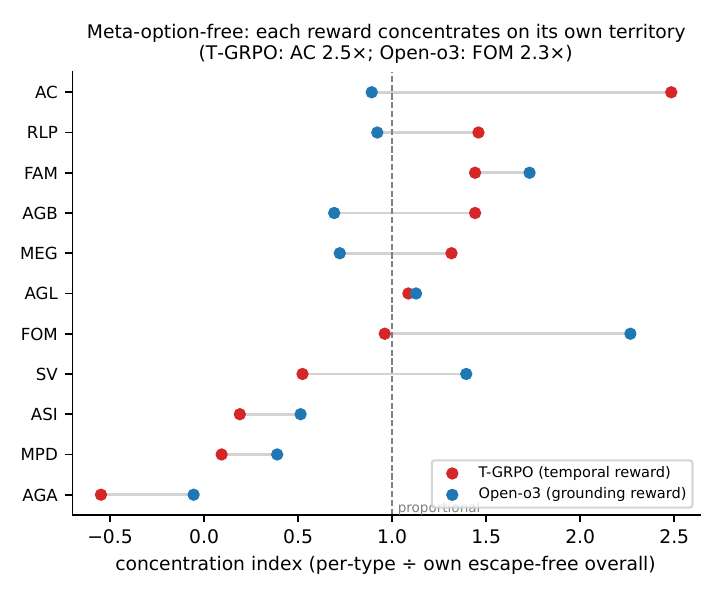}
\caption{Recipe contrast on the eleven meta-option-free question types, as concentration indices where
the tax of each type is divided by that recipe's own mean tax on the meta-option-free items, so $1.0$ is a proportional share. Type abbreviations follow Table~\ref{tab:types}.
The levels differ (Open-o3 $+7.72$ against T-GRPO $+2.79$), so the normalization isolates where each reward
concentrates rather than how much it adds. The temporal reward peaks on action counting ($2.49\times$, against
$0.89\times$ for the grounding reward) and the grounding reward peaks on false-object memory
($2.27\times$, against $0.96\times$), with the two orderings crossing on most types.}
\label{fig:recipe}
\end{figure}

We divide each type's tax by the recipe's own mean tax on the items without the meta-option (\S\ref{sec:metaoption}), which cover eleven types. This mean is $+2.79$ for T-GRPO ($n{=}1065$) and $+7.72$ for Open-o3 ($n{=}1018$), so that a value of one is a proportional share. On this scale the two profiles concentrate on different types. T-GRPO puts $2.49$ times its mean on action counting, a temporal counting type, where the grounding recipe puts only $0.89$ times its mean. Open-o3 puts $2.27$ times its mean on false-object memory and $1.73$ times on false-action memory, where T-GRPO puts $0.96$ and $1.44$ times. The crossing is present in absolute terms too. Action counting is identical across recipes ($+6.93$ vs $+6.88$) while false-object memory is $6.5\times$ larger under the grounding reward ($+2.68$ vs $+17.5$). The direct paired contrast $\text{OPEN-O3}-\text{RL}$ is null on temporal shot ordering ($+1.08$, n.s.) and large on the grounding and memory types, with $+14.99$ on false-object memory ($t{=}9.14$), $+10.47$ on scene verification ($t{=}9.37$), $+8.79$ on false-action memory ($t{=}6.58$), and significant values on five further grounding and localization types. On questions free of the meta-option, the shape of the tax across question types differs between the two recipes (Figure~\ref{fig:recipe}).

\textbf{Limitation.} The two pipelines differ in optimizer, SFT corpus and auxiliary supervision at
the same time, so this is an observed contrast between two systems rather than a controlled
attribution to the reward. \S\ref{sec:tvbench} and \S\ref{sec:internvl} show that the tax itself
replicates on other benchmarks and other model sizes, but neither isolates the reward. Other video RL recipes use still other reward designs \citep{videochatr1,timer1,spacer,sophiavl,rlvideollm}.

\subsection{A meta-option confound, and the tax with it removed}\label{sec:metaoption}
Two HERBench types embed a meta-option (\emph{``at least two descriptions do not accurately reflect any shot''}), ordering in all $152$ items, scene verification in $109$ of $328$. Models select it at nearly the same rate in both types ($0.76$ and $0.78$), but it is \emph{never} correct in ordering ($0/152$) and \emph{always} correct in scene verification ($109/109$). Ordering accuracy therefore sits below the $1/5$ chance level ($0.053$ for SFT and $0.079$ for RL), as the selection rate alone predicts. The ordering tax lives there. Splitting the SFT${\to}$RL core gives $+14$ ($n{=}112$, $t{=}19.6$) where both checkpoints chose the meta-option versus $+0.89$ ($n{=}20$, n.s.) where neither did. The inflation is not reward-specific. The grounding recipe inflates the same response by $+13.8$, and in scene verification, where choosing it is \emph{correct}, confidence in it still rises $+13.39$ ($t{=}15.0$). Post-training thus adds about $14$ points of certainty to this meta-response wherever it appears, regardless of reward or of correctness, and only whether the option is labeled correct decides whether it shows up as tax. We report this as a finding in its own right, since RLVR makes the model more certain that a question cannot be answered as posed. This fits reports that reasoning can raise certainty beyond what the evidence supports \citep{guan2025,lacombe2025}. \textbf{With the confound removed}, that is, with all $155$ shared failures that contain the meta-option dropped ($138$ in ordering and $17$ in scene verification), the remaining eleven types still carry $+2.79$ ($t{=}14.08$, $n{=}1065$) under the temporal reward and $+7.72$ ($n{=}1018$) under the grounding reward. Every per-type claim here is stated on that basis. The ordering row of Table~\ref{tab:types} and the pooled ordering relief of \S\ref{sec:pooling} are statements about the meta-response, not about temporal reasoning.
The tendency is not learned from the training data, since \emph{none} of the $31{,}470$ multiple-choice items in the public
Video-R1 training set contains a meta or abstention option. RL amplifies certainty in a
response type it was never trained on.

\subsection{External replication on TVBench}\label{sec:tvbench}
TVBench \citep{tvbench} uses different source videos and a variable number of options, and it was built to remove the single-frame and text-only shortcuts that affect earlier video benchmarks such as MVBench \citep{mvbench,buch2022,lei2023}. Over all $1963$ items, $\tax(\text{SFT}{\to}\text{RL})$ for the public pair is $+1.57$ ($t{=}12.02$, $1097$ shared failures). By task it is $+4.08$ on object shuffle ($t{=}26.01$), $+3.04$ on action sequence, $+2.46$ on moving direction, $+2.44$ on egocentric sequence, null on action count and object count, and $-2.62$ on scene transition ($t{=}-5.53$). The tax therefore reproduces on a second benchmark, but the task name does not decide it. A task that is not about order carries tax, a task about order moves negative, and a counting task is null although the counting types of HERBench carry a large tax. This agrees with audits showing that a task label about temporal order does not guarantee that answering it depends on temporal information \citep{vdg}.

\subsection{A second model family and scale with InternVL3.5}\label{sec:internvl}
InternVL3.5-8B \citep{internvl35} uses a different vision encoder with a Qwen3 language model and has released SFT and Cascade-RL checkpoints, which we evaluate, like every InternVL3.5 result here, at $8$ frames of $448 \times 448$ pixels. For this pair, $\tax(\text{SFT}{\to}\text{RL})$ is positive and significant on \emph{every} type on both benchmarks, with $+8.6$ ($t{=}32$) on the TVBench tasks that are not about order, $+5.1$ ($t{=}18$) on those that are, and $+9.1$ ($t{=}37$) on HERBench, with no drop in accuracy. The \emph{ranking} of types differs sharply. The InternVL cost peaks on multi-entities grounding ($+13.1$) and people counting ($+11.2$), and temporal shot ordering sits in the middle. The tax therefore appears in a second model family, while its distribution over types depends on the model and the recipe.

\textbf{A scale axis within one lineage.} The same SFT${\to}$RL pair at 2B, 8B and 14B reproduces the tax at every size, with $+6.97$, $+9.06$ and $\mathbf{+14.87}$ on HERBench and $+7.15$, $+7.02$ and $\mathbf{+14.26}$ on TVBench ($t$ between $28$ and $45$). The tax therefore \emph{does not shrink with scale} and is largest at 14B. Three sizes do not support a scaling law, and the claim we make is only that the tax does not weaken. The distribution over types changes at every size. The 14B cost peaks on appearance-grounded types, and its TVBench scene\_transition tax is $+19.3$, the very task that moves negative under Qwen T-GRPO.

\FloatBarrier
\section{Advantage decomposition}\label{app:lemma}

For a prompt with group accuracy $p_q$ and rollout $o_i$ with sequence confidence $c_i$, taken as the length-normalized geometric mean of the token probabilities, the penalized reward, of the same form as the confidence-weighted penalty on incorrect responses in LENS \citep{lens2025}, is:
\begin{equation}
r_i = R_{\text{correctness}}(o_i) - \lambda\, g\, \mathbf{1}[\text{wrong}_i]\, c_i ,
\label{eq:reward}
\end{equation}
with a gate $g$ that is constant within the group, $g{=}1{-}p_q$ for the gated penalty and $g{=}1$ for the ungated one. The penalty applies only to rollouts whose answer is wrong, and confidence sets the size of the penalty rather than detecting errors.

\begin{lemma}[Advantage decomposition of a uniform confidence penalty]\label{lem:decomp}
Fix one prompt with $G$ rollouts, rewards $r_i$ as in Eq.~\ref{eq:reward}, GRPO advantages $A_i=(r_i-\bar r)/\sigma_r$, and let $\bar c_w$ be the mean confidence over the wrong rollouts. The contribution of the penalty to the advantages splits exactly into two orthogonal components.
(i) A \textbf{margin term}, the group-constant amount $\lambda g\,\bar c_w/\sigma_r$ by which every wrong rollout is lowered relative to every correct one. It points in the same direction as the separation that the correctness reward already provides and carries no information about confidence within either subset.
(ii) A \textbf{calibration term}, the component $-\lambda g\,(c_i-\bar c_w)/\sigma_r$ centered within the wrong rollouts. It is the only component that orders rollouts by confidence, and its size in advantage units is $\lambda g\,\sd(c\,|\,\mathrm{wrong})/\sigma_r$.
\end{lemma}
Within the wrong rollouts the calibration term is the only difference in reward, so it always orders them by confidence, however small it is. What the gate controls is how large that ordering is next to the correctness signal, which separates correct from wrong rollouts by $1/\sigma_r \approx 3$ in advantage units. At the empirical operating point ($p_q \approx 0.71$, so $g \approx 0.29$, and $\sigma_r \approx 0.3$) the calibration term is about $0.2$ in the same units, so its push on the policy is small next to the correctness signal. The lemma therefore predicts, before training, that the gated penalty will match the untreated baseline, and \S\ref{sec:gated} confirms this.

\textbf{Relation to prior theory.} Prior theory in text-domain calibration RL explains why the base objective harms calibration. One account is that advantages which ignore uncertainty misalign the gradient with calibration
\citep{capo}, and another is that accuracy and calibration objectives conflict in their gradients when
both act on a verbalized confidence \citep{dcpo}. Lemma~\ref{lem:decomp} analyzes the fix instead of
the failure. It asks how much of an added penalty carries any signal that orders rollouts by confidence,
it gives a prediction stated before training, and it places the role of $\sigma_r$ precisely,
since normalization scales the calibration term but cannot create or destroy the ordering it induces. The sequence confidence $c_i$ is the same quantity that C$^2$GSPG calibrates to the reward with a cross-entropy regularizer \citep{c2gspg}, so the lemma also describes how much ordering signal such a regularizer adds on a single prompt. More broadly, RLVR is known to sharpen the output distribution of the base model \citep{yue2025,cui2025entropy}. The tax is related to this sharpening, but it is measured on a readout that the reward never trains, and part of it changes the direction of the option logits rather than only their scale (\S\ref{sec:structure}).

\textbf{The difficulty gate is tested rather than assumed.} The $(1{-}p_q)$ gate reflects the hypothesis that RL harms calibration mainly on items beyond the model's reach, a hypothesis our diagnosis does not support (\S\ref{sec:difficulty}). The ungated penalty removes the gate so that its effect can be measured directly.

\FloatBarrier
\section{The reward-side interventions in full}\label{app:reward}

Table~\ref{tab:rewardruns} lists the training configurations at $\lambda{=}0.5$ together with the two baselines, and Table~\ref{tab:rewardresults} adds the later placements and the strength sweeps, which use the same setup. Every run is evaluated with the diagnosis readout on the full HERBench set and on TVBench, and every comparison is a paired estimate on the same items against the same evaluation of the
untreated baseline. We stated one primary endpoint before running any of these, namely that the improvement over the
untreated baseline should concentrate on the question types that the T-GRPO reward inflates.

\begin{table}[h]
\caption{The configurations we trained at $\lambda{=}0.5$. All share the same data, training seed, $300$ steps, learning rate, KL
coefficient and GPU count, so the only difference between rows is the penalty itself. ``Gate'' is the
factor $g$ in Eq.~\ref{eq:reward} and ``confidence term'' is what the penalty is computed on. The
gated row is the one Lemma~\ref{lem:decomp} predicts will have no effect.}
\label{tab:rewardruns}
\centering\small
\begin{tabular}{llll@{\hspace{1em}}l}
\toprule
Configuration & $\lambda$ & Gate & Confidence term & Tests \\
\midrule
untreated baseline & $0$ & $-$ & $-$ & no penalty \\
baseline, re-run & $0$ & $-$ & $-$ & baseline re-run difference \\
no-normalization control & $0$ & $-$ & $-$ & the normalization account \\
gated penalty & $0.5$ & $1{-}p_q$ & sequence confidence & the gate \\
ungated penalty & $0.5$ & $1$ & sequence confidence & removing the gate \\
shuffled-evidence penalty & $0.5$ & $1$ & confidence after shuffling & placement \\
reward-scaled penalty & $0.5$ & $1$ & sequence confidence, scaled & placement \\
\bottomrule
\end{tabular}
\end{table}

\subsection{The difficulty gate suppresses the penalty}\label{sec:gated}
The gated penalty is indistinguishable from the untreated baseline (Table~\ref{tab:rewardresults}), and on the primary endpoint the sign \emph{inverts}. On temporal shot ordering the gated model is more confident on shared failures, ECE rises from $0.440$ to $0.478$, and accuracy falls from $0.092$ to $0.072$. The training logs agree with the lemma. The penalty was active throughout training, but the gate left the calibration term at about $0.2$ in advantage units, too small next to the correctness signal to change the policy, so the gate suppresses the fix.

\begin{table}[h]
\caption{Training-study results. Every intervention is evaluated against the same evaluation of the
untreated baseline and item-matched on the both-wrong core set (HERBench, $n{\approx}1273$).
``$\times$re-run'' is $|\tax|$ relative to the baseline re-run difference of $+0.07$, so an
intervention at $1\times$ is indistinguishable from re-running the baseline. Penalized runs vary far more than untreated ones (about $0.6$ between runs, \S\ref{sec:reward}), so a large ratio here does not by itself mean that an effect replicates. AUROC differences should be read
against the $+0.0095$ that separates two untreated runs, which no intervention clearly exceeds.
Dashes mark quantities that do not apply or were not measured.}
\label{tab:rewardresults}
\centering\small
\begin{tabular}{lrrrrrr}
\toprule
Intervention & $\tax(\text{baseline}{\to}\cdot)$ & $t$ & Ordering & Acc. & AUROC & $\times$re-run \\
\midrule
untreated baseline            & $-$ & $-$ & $-$ & $0.354$ & $0.646$ & $-$ \\
baseline, re-run              & $+0.07$ & $+1.08$ & $-0.59$ & $0.350$ & $0.656$ & $1\times$ \\
no-normalization control      & $+0.76$ & $+13.0$ & $+0.92$ & $0.352$ & $0.651$ & $11\times$ \\
gated penalty                 & $+0.08$ & $+1.36$ & $+1.92$ & $0.353$ & $0.653$ & ${\approx}1\times$ \\
ungated penalty               & $-0.93$ & $-12.0$ & $-0.61$ & $0.345$ & $0.661$ & $13\times$ \\
ungated penalty, run 2        & $-0.33$ & $-3.92$ & $-4.26$ & $0.345$ & $0.653$ & $5\times$ \\
ungated penalty, run 3        & $+0.45$ & $+6.21$ & $-1.60$ & $0.350$ & $0.655$ & $6\times$ \\
shuffled-evidence penalty     & $-0.14$ & $-2.08$ & $-0.04$ & $0.348$ & $0.653$ & $2\times$ \\
reward-scaled penalty         & $+0.32$ & $+5.42$ & $+0.32$ & $0.349$ & $0.657$ & $5\times$ \\
evidence-dependent, $\lambda{=}4$  & $-0.33$ & $-4.55$ & $-2.34$ & $0.352$ & $0.648$ & $5\times$ \\
evidence-dependent, $\lambda{=}10$ & $-0.86$ & $-10.7$ & $-2.31$ & $0.350$ & $0.656$ & $12\times$ \\
evidence-dependent, $\lambda{=}10$, run 2 & $-0.43$ & $-4.97$ & $-3.38$ & $0.346$ & $0.661$ & $6\times$ \\
evidence-dependent, $\lambda{=}10$, run 3 & $+0.09$ & $+1.40$ & $-1.47$ & $0.350$ &$-$ & $1\times$ \\
evidence-dependent, $\lambda{=}20$ & $+0.01$ & $+0.13$ & $-1.27$ & $0.354$ & $0.643$ & ${<}1\times$ \\
adaptive multiplier, seed 1 & $+0.15$ & $+2.4$ & $-0.67$ & $0.352$ & $-$ & $2\times$ \\
adaptive multiplier, seed 2 & $-0.20$ & $-3.1$ & $-1.50$ & $0.349$ & $-$ & $3\times$ \\
adaptive multiplier, seed 3 & $-0.76$ & $-9.9$ & $-2.27$ & $0.350$ & $-$ & $11\times$ \\
answer-span penalty, $\lambda{=}0.5$ & $+0.36$ & $+5.92$ & $+1.08$ & $0.350$ & $0.652$ & $5\times$ \\
answer-span penalty, $\lambda{=}1$ & $-0.07$ & $-1.31$ & $+0.75$ & $0.350$ & $0.658$ & $1\times$ \\
\bottomrule
\end{tabular}
\end{table}

\subsection{The ungated penalty acts but misses the target}\label{sec:ungated}
Removing the gate lets the penalty act (Table~\ref{tab:rewardresults}). The tax goes negative and
significant on ten of the twelve types, separation improves, and the effect splits the way the
design intends, since confidence on correct answers falls by $0.4$ while confidence on wrong answers
falls by $1.1$. The cost is $0.9$ accuracy points, and aggregate ECE does not move. In this run the
primary endpoint inverts. The relief is largest on the types whose diagnosed tax was small or
null and nearly smallest on temporal shot ordering ($-0.61$, $t{=}-2.9$), so it runs opposite to the
diagnosed tax across types, and TVBench shows the same shape, where the tasks about order receive half the
relief of the other tasks. That pattern motivated the placement variants below, but it is specific to this run. A
replicate of the same configuration relieves ordering by $-4.26$ instead of $-0.61$, and across the three runs
of the ungated penalty the aggregate spans $-0.93$ to $+0.45$ and crosses zero. Several types move
further between two runs of the same penalty than between different penalties. We therefore treat the
idea that a penalty blind to the reward may leave the excess where the reward keeps pushing as a
hypothesis that the remaining variants probe, rather than as an established result.

\subsection{Standard-deviation normalization does not explain the video tax}\label{sec:nonorm}
The no-normalization control removes the division by the group standard deviation, as proposed to remove a difficulty bias in GRPO \citep{liu2025drgrpo}. This halves the mean gradient norm ($2.59$ to $1.32$), which confirms that the change took effect. If the tax were an artifact of this normalization \citep{bereket2025}, the control should relieve it. It does not (Table~\ref{tab:rewardresults}). The tax is positive on all twelve types, ECE rises, and TVBench is null in both groups of tasks. The normalization is therefore not necessary for the tax in this setting, which limits the scope of the text-domain account without contradicting it. Lemma~\ref{lem:decomp} gives that account a precise place, since normalization enters only through $\sigma_r$, which scales the calibration term but does not create its ordering.

\subsection{The shuffled-evidence penalty fails in an informative way}\label{sec:shuffled}
The shuffled-evidence penalty computes the confidence of each rollout again after shuffling the frames and penalizes that value. It fails its primary criterion
(Table~\ref{tab:rewardresults}). It delivers one sixth of the relief of the ungated penalty, only
about twice the difference between two untreated runs, and on temporal shot ordering it does nothing at all ($t{=}-0.19$).
On TVBench the tasks about order move the wrong way ($+0.28$, $t{=}3.27$) while the other tasks are
null. What little relief it gives moves to the memory types and again runs opposite to the diagnosed
tax across types ($\rho{=}-0.77$, $p{=}0.015$), which resembles reward bias substitution, where a penalty on one proxy moves the optimization pressure onto a correlated one \citep{lamparth2026}. It costs $0.6$ accuracy points, and the one criterion it passes is that separation does
not degrade on either benchmark. The implementation works as intended, since the shuffled confidence stays
below the ordered confidence throughout with gaps of $0.003$ to $0.031$, so the penalty acted on
a real quantity but the wrong one.

The failure is informative for the following reason. Compared with the ungated penalty, the shuffled-evidence
version is weaker and, by design, spares the part of the confidence that depends on the
temporal evidence, penalizing only what survives shuffling. If the excess confidence did not depend on the
evidence, this version should have hit the reward's target harder than the ungated one. Instead the
relief collapses, moves to other types, and inverts on TVBench. What RL adds is therefore
commitment that depends on the evidence and that the reward amplifies, rather than confidence that floats free of the evidence,
and a penalty that spares the evidence-dependent part spares the tax itself. We report this variant as an
ablation that separates two explanations, not as a second proposed method.

\subsection{Moving the penalty or changing its strength does not rescue it}\label{sec:placement}
The reward-scaled penalty multiplies the ungated penalty by $(1{+}\kappa)$ with $\kappa{=}1$ on prompts where the temporal bonus of the reward
fired. We stated three criteria for it before training. It had to relieve temporal shot ordering and the TVBench tasks about order more than the
ungated penalty did, it had to preserve accuracy, and it had to leave separation intact. The bonus
fired on $85\%$ of temporal prompts, so its mean strength is about $1.9$ times that of the ungated penalty. The tax against the untreated baseline is $+0.32$
($t{=}5.42$), with temporal shot ordering at
$+0.32$ and TVBench at the level of the untreated re-run, while accuracy and separation do pass
(Table~\ref{tab:rewardresults}). This value lies inside the range of the three ungated runs ($-0.93$ to $+0.45$), so we do not read it as an overshoot, only as no gain from scaling the penalty to the reward.

The reading of \S\ref{sec:shuffled} suggests one further placement, which is to penalize the evidence-dependent part of the confidence directly,
$r_i = R_{\text{correctness}}(o_i) - \lambda\,\mathbf{1}[\text{wrong}_i]\,(c_i - c_i^{\mathcal{T}})_+$,
where $c_i^{\mathcal{T}}$ is the confidence of the same rollout after shuffling the frames. We set $\lambda{=}4$ so that the calibration term of Lemma~\ref{lem:decomp} matches that of the ungated penalty. The measured gap left this calibration term at $0.07$ to
$0.19$ in advantage units, the range that made the gated penalty inert, so the lemma predicted
no effect. The prediction fails. The tax moves to $-0.33$
($t{=}-4.55$) with temporal shot ordering at $-2.34$ ($t{=}-6.95$), which makes this the first
intervention whose relief follows the diagnosed tax rather than running opposite to it, at accuracy
$0.352$ and with separation flat. The TVBench tasks about order barely move ($-0.08$). The size estimate from the lemma therefore under-predicted a signal aimed at the right quantity, because it bounds how large a term
is and not where it points.

Raising the strength to $\lambda{=}10$ puts the calibration term at $0.2$ to
$0.4$ in advantage units. The overall relief grows to $-0.86$, which is within
run-to-run variation of the ungated penalty's $-0.93$. All twelve types move negative with no significant
inversions, the accuracy cost is half that of the ungated penalty, and TVBench moves to $-0.79$.
Separation does not degrade. Two further runs at $\lambda{=}10$, however, give $-0.43$ and $+0.09$, so its relief does not replicate, and its apparent advantage on the reward's target lies inside the ungated penalty's own range across runs. At $\lambda{=}20$, where the calibration term is $0.45$ in advantage units, the aggregate effect is $+0.01$ at unchanged accuracy. This value is also inside the range of the replicates, so we do not claim a peak in strength. The two tasks that resist relief at lower strengths, object shuffle and scene
transition, move negative only at this strength.

\begin{figure}[t]
\centering
\includegraphics[width=\linewidth]{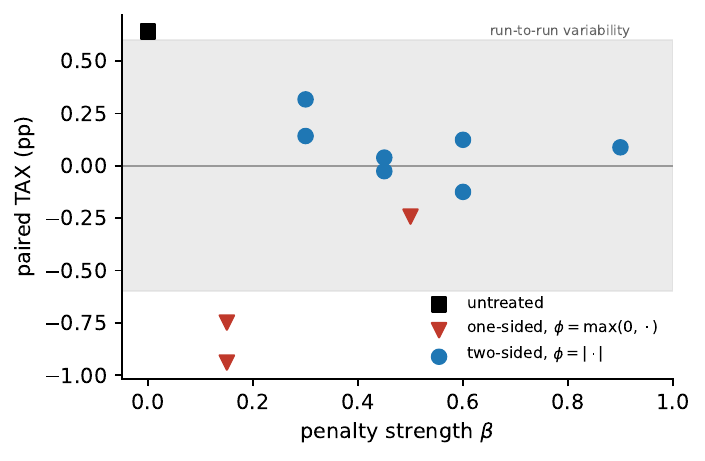}
\caption{RMA across penalty strength $\beta$ at $300$ steps, plotting the tax column of Table~\ref{tab:strength}. The one-sided form has no fixed point, so its strength sets
how far the margin drifts rather than where it stops, and every one-sided run lands below zero, with both runs at $\beta{=}0.15$ outside the run-to-run variability scale.
The two-sided form has a fixed point at $m_\theta = m_{\text{ref}}$, and every run at
$\beta \geq 0.45$ lands within the run-to-run variability scale.}
\label{fig:strength}
\end{figure}

\textbf{The confidence proxy fails.} Restricting the penalized confidence to the answer span, which is the
quantity the diagnosis measures, is ineffective at both strengths we tried. At $\lambda{=}0.5$ it raises the
tax ($+0.36$), and at $\lambda{=}1$, which matches the strength of the ungated penalty, it sits
at the level of the untreated re-run ($-0.07$). The span locator fired on every rollout, so the failure lies in the proxy and
not in the implementation. The two definitions of confidence are related, but the restricted one cannot replace the sequence confidence inside the reward. Of the three levers of the lemma, strength and placement change the result, and the proxy does not.

\textbf{The adaptive multiplier does not settle.} Treating the penalty as a constraint with a multiplier that adapts during training gives $+0.15$, $-0.20$ and $-0.76$ across three seeds. The multiplier keeps drifting and does not settle at a fixed strength.

\subsection{Pooling across runs}\label{sec:pooling}
Reading each run separately overstates what a single run shows. We pool all replicates and charge the
between-run variance explicitly, with a robust method-of-moments estimate in the spirit of \citet{dersimonian1986}, which gives $\sigma_{\text{run}}{=}0.80$ on
HERBench from all pairwise differences between runs of the ungated penalty. Exactly one HERBench type survives pooling in each
penalty family, and it is the reward's target. Temporal shot ordering lands at $-1.17$
$[-1.83, -0.51]$ under the ungated penalty and at $-1.30$ $[-1.97, -0.62]$ under the
evidence-dependent penalty. Nothing else survives in either family. Because ordering is also the type
whose confidence is dominated by the meta-option (\S\ref{sec:metaoption}), the reproducible effect of
penalized training is most safely read as damping certainty in that response rather than as repairing
temporal reasoning.

\FloatBarrier
\section{Readout robustness}\label{app:readout}
At the answer position the Qwen-family checkpoints emit the option letter without a leading space, while our main
readout reads the space-prefixed letter tokens. In a $50$-item audit the full-vocabulary top five tokens at this position are the five unspaced letters, so the main readout is a fixed probe rather than the emitted distribution. We therefore re-scored the full $2000$-item HERBench set
under both readouts for the public pair at $16$ frames and $224$ px. The paired tax $\tax(\text{SFT}{\to}\text{RL})$ is $+4.36$ ($t{=}20.2$, $n{=}1220$) under the main
readout and $+2.52$ ($t{=}10.9$, $n{=}1228$) under the emitted letters. Overall accuracy is
the same under both, and the two readouts pick the same option on $83$ to $85\%$ of items. The size of the tax therefore depends on which tokens are read, but
its sign and significance do not, and both values lie far above the run-to-run variability scale
(\S\ref{sec:reward}). For this reason every comparison in the paper reads both checkpoints the same way and reports only
their difference. \rev{\S\ref{app:emitted} repeats the results for our trained checkpoints under the emitted letters.}

\paragraph{Letter-position bias.} Across all twelve types the models rarely answer A under the main readout. They choose A on $0$ to $7\%$ of items, while A is
the correct answer on $2$ to $25\%$. The same bias is present in the base checkpoint and in every
post-trained one under this readout, so it does not come from RL. Sensitivity of language models to the position and symbol of an option is well documented \citep{zheng2024mcq,pezeshkpour2024}. Because the paired estimator reads both checkpoints the same way, \rev{the bias affects both sides of the difference alike rather than producing the tax}. It does lower absolute accuracy
on types whose correct answer is often A, so single-checkpoint accuracies here should be read with that
in mind.

\begin{revblock}
\FloatBarrier
\section{Replication across four RMA runs}\label{app:replication}
We trained RMA four times at $1200$ steps with the same configuration ($\beta{=}0.45$, two-sided). The runs are independent repetitions without a fixed rollout seed, so they are not matched-seed comparisons against untreated RL. Table~\ref{tab:rep_tax} lists the tax per run on three evaluations, with runs in the same order in every table of the paper. Every run lowers the tax on every evaluation. Table~\ref{tab:rep_acc} gives the accuracy of each run as paired differences on the same $2000$ HERBench items without CoT, with normal-approximation $95\%$ intervals and unadjusted McNemar $p$-values \citep{mcnemar1947}. A second untreated run with the same recipe gives an even larger tax ($+4.42$, $+5.30$ and $+1.35$ on the three evaluations), and every RMA run stays below both untreated runs on every evaluation. Against the mean of the two untreated runs, the four RMA runs remove $64$ to $96\%$ of the spaced tax.

\begin{table}[!htbp]
\centering\small
\caption{Paired tax (pp) of each $1200$-step RMA run against the SFT reference, with the fraction of the tax of untreated run 1 removed in parentheses.}
\label{tab:rep_tax}
\begin{tabular}{lccc}
\toprule
& HERBench, spaced & HERBench, emitted & TVBench\\
\midrule
untreated RL, run 1 & $+3.26\pm0.14$ & $+3.93\pm0.16$ & $+1.05\pm0.14$\\
untreated RL, run 2 & $+4.42\pm0.16$ & $+5.30\pm0.18$ & $+1.35\pm0.11$\\
\midrule
RMA run 1 & $+0.16$ ($95\%$) & $+0.30$ ($92\%$) & $+0.09$ ($92\%$)\\
RMA run 2 & $+1.38$ ($58\%$) & $+1.55$ ($61\%$) & $+0.39$ ($63\%$)\\
RMA run 3 & $+1.36$ ($58\%$) & $+1.54$ ($61\%$) & $+0.81$ ($23\%$)\\
RMA run 4 & $+0.68$ ($79\%$) & $+0.48$ ($88\%$) & $+0.24$ ($77\%$)\\
\midrule
mean removal & $73\%$ & $75\%$ & $64\%$\\
\bottomrule
\end{tabular}
\end{table}

\begin{table}[!htbp]
\centering\small
\caption{HERBench accuracy without CoT (spaced readout) and paired differences in points, with $95\%$ intervals and unadjusted McNemar $p$-values. Differences against untreated RL use run 1.}
\label{tab:rep_acc}
\begin{tabular}{lccc}
\toprule
& accuracy & $\Delta$ vs SFT & $\Delta$ vs untreated RL\\
\midrule
SFT reference & $0.346$ & $-$ & $-$\\
untreated RL, run 1 & $0.355$ & $+0.85$ $[-0.17, +1.87]$, $p{=}0.125$ & $-$\\
untreated RL, run 2 & $0.356$ & $+0.90$ $[-0.03, +1.83]$, $p{=}0.073$ & $-$\\
RMA run 1 & $0.351$ & $+0.45$ $[-0.38, +1.28]$, $p{=}0.34$ & $-0.40$ $[-1.46, +0.66]$, $p{=}0.52$\\
RMA run 2 & $0.353$ & $+0.65$ $[-0.11, +1.41]$, $p{=}0.12$ & $-0.20$ $[-1.20, +0.80]$, $p{=}0.77$\\
RMA run 3 & $0.341$ & $-0.55$ $[-1.26, +0.16]$, $p{=}0.17$ & $-1.40$ $[-2.44, -0.36]$, $p{=}0.010$\\
RMA run 4 & $0.344$ & $-0.25$ $[-1.03, +0.53]$, $p{=}0.62$ & $-1.10$ $[-2.13, -0.07]$, $p{=}0.045$\\
\bottomrule
\end{tabular}
\end{table}

\FloatBarrier
\section{The emitted readout for the trained checkpoints}\label{app:emitted}
RMA is trained and evaluated in the main text on the space-prefixed letters, while the model emits unspaced letters (\S\ref{app:readout}). Table~\ref{tab:emitted} repeats the $1200$-step results on the unspaced letters. RMA never sees this readout during training, so these numbers measure transfer. Every run lowers the tax and improves Brier and NLL over both untreated runs, and ECE falls from $0.210$ to between $0.176$ and $0.190$. Against the mean of the two untreated runs, the four runs remove $66$ to $94\%$ of the tax on this readout. No run differs significantly from the first untreated run in accuracy. The second untreated run reaches $0.362$ on this readout, $1.3$ to $1.9$ points above the RMA runs. After TS, Brier lies between $0.744$ and $0.746$ for every checkpoint. Table~\ref{tab:thresholds_all} gives the threshold table on this readout.

\begin{table}[!htbp]
\centering\small
\caption{Emitted (unspaced) readout at $1200$ steps on all $2000$ HERBench items. The $p$-value is an unadjusted McNemar test against untreated RL.}
\label{tab:emitted}
\begin{tabular}{lcccccc}
\toprule
& TAX (pp) & removed & Brier & NLL & accuracy & $p$ vs untreated\\
\midrule
SFT reference & $-$ & $-$ & $0.791$ & $1.635$ & $0.346$ & $-$\\
untreated RL, run 1 & $+3.93\pm0.16$ & $-$ & $0.811$ & $1.705$ & $0.350$ & $-$\\
RMA run 1 & $+0.30$ & $92\%$ & $0.792$ & $1.638$ & $0.345$ & $0.426$\\
RMA run 2 & $+1.55$ & $61\%$ & $0.801$ & $1.665$ & $0.349$ & $1.000$\\
RMA run 3 & $+1.54$ & $61\%$ & $0.803$ & $1.673$ & $0.343$ & $0.165$\\
RMA run 4 & $+0.48$ & $88\%$ & $0.797$ & $1.654$ & $0.343$ & $0.105$\\
untreated RL, run 2 & $+5.30\pm0.18$ & $-$ & $0.814$ & $1.718$ & $0.362$ & $0.019$\\
\bottomrule
\end{tabular}
\end{table}

\FloatBarrier
\section{Confidence after chain-of-thought}\label{app:cot}
The main readout skips the CoT because confidence in the answer letter saturates after it (\S\ref{sec:setup}). We therefore measure confidence after reasoning in a second way. For each of the $2000$ HERBench items we sample $k{=}5$ reasoning chains and take the share of chains that agree with the majority answer as the confidence, with the majority answer as the prediction. Pairs with an unparsable answer are excluded. This measures confidence in the answer produced after reasoning, not uncertainty within the reasoning trace.

On this measure the tax of the first untreated run is $+11.51\pm0.75$, and the four RMA runs remove $32$ to $47\%$ of it. The second untreated run gives a smaller value on this measure ($+7.30$), so the reduction is clear only against the first run, and we regard the result under CoT as preliminary. Because agreement over five samples takes only a few values, we also recalibrate each model with labels before computing the tax. For each model separately, we map each agreement value to the accuracy of the items with that value, fitting the map on one half of the items and applying it to the other half ($2$-fold cross-fitting), so no item is scored with its own label. After this recalibration, untreated RL keeps $+3.11\pm0.31$, and the four RMA runs keep $-0.29$, $+0.69$, $+0.95$ and $+0.84$, removing at least $69\%$ of what post-hoc correction leaves. The exact values change by about $0.3$ with the random fold split. Under CoT, RMA has an accuracy cost (Table~\ref{tab:cot}).

\begin{table}[!htbp]
\centering\small
\caption{Confidence after CoT ($k{=}5$ agreement) at $1200$ steps on HERBench. RMA values are ranges over four runs. Accuracy counts items with at least one parsable answer. Counting unparsable items as wrong gives $0.293$ for SFT, $0.322$ for untreated RL and $0.289$ to $0.298$ for RMA.}
\label{tab:cot}
\begin{tabular}{lccc}
\toprule
& accuracy & TAX, raw (pp) & TAX after recalibration (pp)\\
\midrule
SFT reference & $0.299$ & $-$ & $-$\\
untreated RL & $0.325$ & $+11.51\pm0.75$ & $+3.11\pm0.31$\\
RMA (4 runs) & $0.296$ to $0.307$ & $32$ to $47\%$ removed & $-0.29$ to $+0.95$\\
\bottomrule
\end{tabular}
\end{table}

\FloatBarrier
\section{Selective prediction including changed predictions}\label{app:selective}
Whereas the paired estimator conditions on shared failures and Table~\ref{tab:oppoint} restricts to unchanged predictions, this section includes every item. Table~\ref{tab:groups} splits the $2000$ HERBench items by how the prediction changes from SFT to untreated RL. RL raises confidence in all four groups, including the items on which it introduces new errors, and every RMA run attenuates the increase in every group. Table~\ref{tab:thresholds_all} gives the threshold-based operating point on all items for both readouts. In all $32$ comparisons ($2$ readouts, $4$ thresholds, $4$ runs), every RMA run accepts fewer items than untreated RL with a lower error rate among them. AURC stays between $0.512$ and $0.519$ for every $1200$-step checkpoint, so RL shifts the operating point of a fixed threshold rather than ranking quality.
Figure~\ref{fig:rc} shows the full risk-coverage curves, which nearly coincide for every checkpoint.

\begin{figure}[!htbp]
\centering
\includegraphics[width=.5\linewidth]{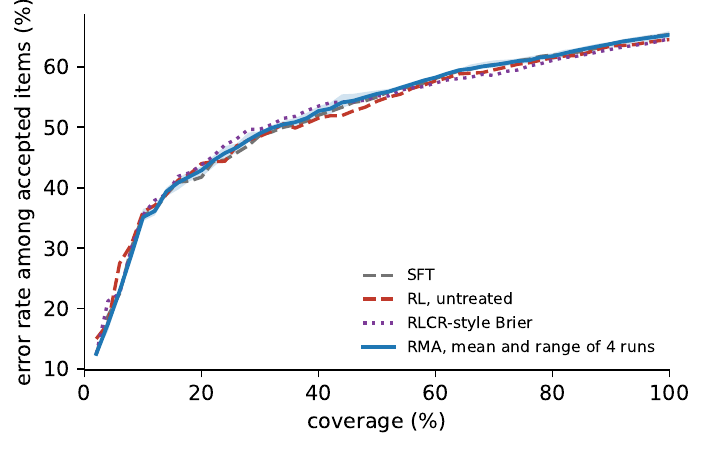}
\caption{Risk-coverage curves at $1200$ steps on all $2000$ HERBench items (spaced readout). Items are accepted in order of decreasing confidence. The curves nearly coincide, so RL and RMA leave ranking quality largely unchanged, while a fixed threshold still moves (Table~\ref{tab:thresholds_all}). RMA is the mean and range of four runs.}
\label{fig:rc}
\end{figure}

\begin{table}[!htbp]
\centering\small
\caption{Mean confidence change against SFT (pp, spaced readout) in four groups defined by SFT and untreated RL on the same items. ``Fixed by RL'' is wrong under SFT and right under RL.}
\label{tab:groups}
\begin{tabular}{lccc}
\toprule
group & items & untreated RL & RMA (4 runs)\\
\midrule
both correct & $647$ & $+4.01$ & $+0.04$ to $+1.44$\\
both wrong & $1244$ & $+3.26$ & $+0.17$ to $+1.38$\\
fixed by RL & $63$ & $+1.11$ & $-0.35$ to $+0.99$\\
newly broken by RL & $46$ & $+1.33$ & $-0.03$ to $+0.75$\\
\bottomrule
\end{tabular}
\end{table}

\begin{table}[!htbp]
\centering\small
\caption{Items accepted and error rate among them (\%) at confidence threshold $\tau$, on all $2000$ HERBench items at $1200$ steps. RMA values are ranges over four runs.}
\label{tab:thresholds_all}
\footnotesize\setlength{\tabcolsep}{2pt}
\begin{tabular}{llcccc}
\toprule
readout & model & $\tau{=}0.6$ & $\tau{=}0.7$ & $\tau{=}0.8$ & $\tau{=}0.9$\\
\midrule
spaced & SFT & $447$ / $44.3$ & $261$ / $36.4$ & $161$ / $30.4$ & $81$ / $19.8$\\
& untreated & $588$ / $48.3$ & $375$ / $42.7$ & $223$ / $37.2$ & $117$ / $26.5$\\
& RMA & $448$--$488$ / $44.4$--$45.7$ & $256$--$303$ / $36.3$--$40.6$ & $157$--$176$ / $28.7$--$32.4$ & $80$--$91$ / $16.2$--$19.8$\\
\midrule
emitted & SFT & $579$ / $48.0$ & $354$ / $42.9$ & $219$ / $35.2$ & $119$ / $21.8$\\
& untreated & $743$ / $51.7$ & $498$ / $47.0$ & $314$ / $41.7$ & $166$ / $31.9$\\
& RMA & $578$--$649$ / $49.8$--$51.0$ & $357$--$410$ / $42.9$--$46.7$ & $212$--$251$ / $35.8$--$37.8$ & $110$--$132$ / $18.2$--$26.8$\\
\bottomrule
\end{tabular}
\end{table}

\FloatBarrier
\section{Ablation of the auxiliary term}\label{app:aux}
The implemented RMA objective includes an auxiliary cross-entropy term with weight $0.10$ (\S\ref{app:training}). It fired on about $1\%$ of training steps, but activation rate alone does not show that its effect is negligible. To test this, we retrained RMA without it for $1200$ steps with the same recipe. Table~\ref{tab:aux} compares this single run with the four full runs. The reduction lies inside the full-objective range on the spaced readout, the emitted readout and TVBench, and slightly above it under CoT. Its accuracy is $0.348$, within noise of untreated RL ($0.355$). The margin anchor of Eq.~\ref{eq:rma} alone accounts for most of the reduction. As this ablation is a single run, we do not rule out a small contribution from the auxiliary term.

\begin{table}[!htbp]
\centering\small
\caption{Fraction of the untreated tax removed at $1200$ steps, with and without the auxiliary term.}
\label{tab:aux}
\begin{tabular}{lcccc}
\toprule
& spaced & emitted & TVBench & CoT\\
\midrule
full objective (4 runs) & $58$ to $95\%$ & $61$ to $92\%$ & $23$ to $92\%$ & $32$ to $47\%$\\
without auxiliary term (1 run) & $66\%$ & $75\%$ & $43\%$ & $52\%$\\
\bottomrule
\end{tabular}
\end{table}
\end{revblock}

\FloatBarrier
\section{Limitations}\label{app:limitations}
The study covers multiple-choice video QA only. \rev{The main results read confidence without CoT through a fixed letter probe, while the CoT analysis (\S\ref{app:cot}) measures it as agreement among sampled answers after reasoning, with the final answer still multiple-choice. It does not measure uncertainty within the reasoning trace, and free-form answers remain future work. RMA has an accuracy cost under CoT ($0.296$ to $0.307$ against $0.325$ for untreated RL and $0.299$ for SFT), and without CoT two of the four runs are nominally below untreated RL. The four RMA runs are independent repetitions rather than matched-seed comparisons, and the ablation of the auxiliary term is a single run. The accuracy of untreated RL also varies between runs ($0.350$ and $0.362$ on the emitted readout), so the accuracy cost of RMA depends on which untreated run it is compared with.} The training study uses one backbone, one SFT reference and one training recipe. The InternVL3.5 results show that the tax itself appears in a second model family, but both families share a Qwen-family language model, so independence from the backbone is not established. The contrast between T-GRPO and Open-o3 compares two full pipelines that differ in optimizer, SFT data and auxiliary supervision as well as in reward, so it is an association with the training recipe rather than a controlled attribution to the reward. Finally, most training runs used no fixed rollout seed, so single-run comparisons are read against the run-to-run variability scale of \S\ref{sec:reward}.

\end{document}